\documentclass{article}

\usepackage[main,final]{neurips_2026}

\usepackage[utf8]{inputenc} %
\usepackage[T1]{fontenc}    %
\usepackage{hyperref}       %
\usepackage{url}            %
\usepackage{booktabs}       %
\usepackage{amsfonts}       %
\usepackage{nicefrac}       %
\usepackage{microtype}      %
\usepackage{xcolor}         %

\usepackage{amssymb}        %

\usepackage{amsmath}        %
\usepackage{amsthm}         %
\usepackage{graphicx}       %
\usepackage{multirow}       %
\usepackage{algorithm}      %
\usepackage{algpseudocode}  %
\usepackage{float}          %

\newtheorem{theorem}{Theorem}

\title{PACO: Partial-order-Augmented Continuous Optimization for Differentiable Causal Discovery}

\author{%
  Xiaoxuan Li \\
  UNSW Sydney \\
  \texttt{z5261241@ad.unsw.edu.au} \\
  \And
  Junda Wu \\
  Adobe Research \\
  \texttt{jundaw@adobe.com} \\
  \And
  Julian McAuley \\
  University of California San Diego \\
  \texttt{jmcauley@ucsd.edu} \\
  \AND
  Lina Yao \\
  UNSW Sydney \\
  \texttt{lina.yao@unsw.edu.au} \\
  \And
  Tong Yu\thanks{Corresponding author.}\\
  Adobe Research \\
  \texttt{tyu@adobe.com} \\
}

\begin{document}

\maketitle

\begin{abstract}

Differentiable structure learning transforms DAG discovery from a combinatorial search into a continuous optimization problem, enabling gradient-based recovery of causal structures. In many applications, researchers possess partial-order priors over the variables (e.g., from biological signaling cascades or temporal ordering), which substantially narrow the space of plausible causal graphs. Existing approaches integrate such priors by decomposing the prior order graph into a collection of paths and evaluating prior-aware acyclicity constraints path by path; this is correct but its constraint-evaluation cost scales linearly with the number of induced maximal paths, a bottleneck for multi-chain priors. We propose PACO, Partial-order-Augmented Continuous Optimization, which encodes the same partial-order compatibility through a single masked-reachability matrix, that masks the matrix exponential of the learned graph by the strict transitive closure of the prior. The constraint and its Frechet-adjoint gradient are computed in a single $2d{\times}2d$ block matrix exponential whose dominant cost is independent of the number of induced prior paths. We prove that PACO has the same exact zero-level feasible set as the path-decomposition formulation. Across synthetic and real-data experiments under matched priors and dataset seeds, PACO matches path-decomposition on structural recovery and substantially reduces wall-clock cost in multi-chain prior settings.

\end{abstract}

\section{Introduction}

Causal discovery aims to recover a directed acyclic graph (DAG) from data. In many scientific settings, data are not the only source of information: researchers often possess partial ordering knowledge, such as that a treatment or earlier cohort measurement precedes a later outcome \citep{bang2026temporal}, an upstream molecular event precedes a downstream signaling response \citep{sachs2005causal}, or a temporal process constrains the direction of influence \citep{spirtes2016causal}. Such knowledge is rarely a complete causal graph. More often, it is a partial order: a sparse set of precedence relations that should be respected by any plausible learned graph.

\begin{figure}[t]
    \centering
    \includegraphics[width=\textwidth, height=0.25\textheight, keepaspectratio=false]{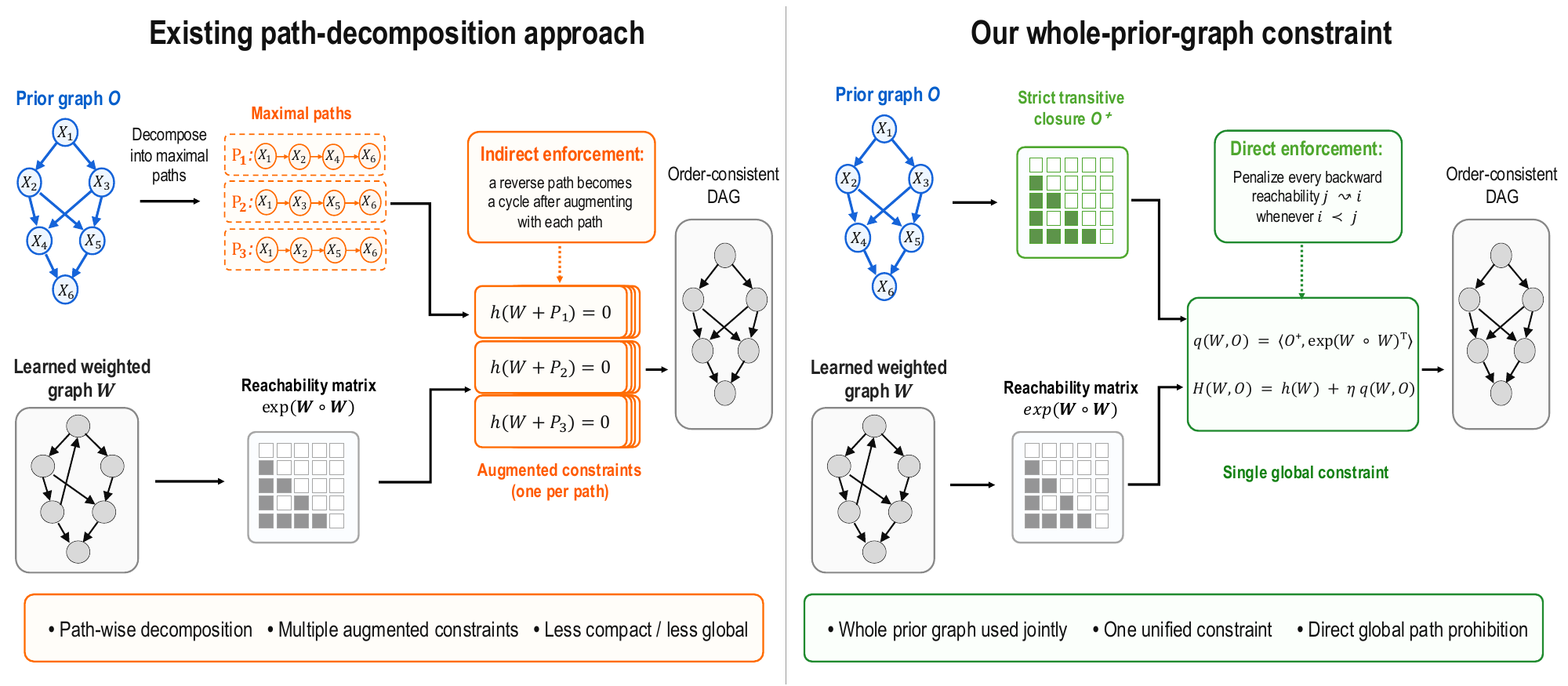}
    \caption{Overview of PACO. \textbf{Left}: existing path-decomposition methods \citep{ban2024partialorders} decompose $O$ into maximal paths $\mathcal{P}(O^-)$ ($P_1, P_2, P_3$ depicted; the full set may contain more) and impose one augmented acyclicity constraint per path, depicted here as $h(W+P_p)=0$ for visual clarity (the full path-augmented adjacency $\mathcal{A}(W,p)$ is defined in Section~\ref{sec:prelim}). \textbf{Right}: PACO forms a single global constraint $H_{\mathrm{PACO}} = h(W) + \eta\, q_{\mathrm{PACO}}(W;O)$, masking the reachability matrix $\exp(W\circ W)$ by the strict transitive closure $O^+$ to penalize every learned reverse path $j \rightsquigarrow i$ whenever $i \prec j$. Both admit the same family of feasible DAGs (Section~\ref{sec:methodology}).}
    \label{fig:paco-overview}
\end{figure}

Differentiable structure learning methods such as NOTEARS \citep{zheng2018dags} convert DAG learning into continuous optimization by replacing the combinatorial acyclicity constraint with a smooth equality constraint. This line of work has enabled the use of standard gradient-based optimization tools for linear and nonlinear causal discovery. However, incorporating partial-order priors into this framework remains subtle. A prior edge $i \prec j$ does not simply mean that the learned graph must include $i \to j$; rather, it means that the learned graph should not contain edges or directed paths that make $j$ precede $i$. Encoding this is non-trivial because partial-order compatibility is a path-level property rather than an edge-level one: a simple edge mask cannot rule out indirect reverse paths, while merging the prior graph with the learned graph inside a standard acyclicity constraint can be overly restrictive, rejecting graphs that do not violate any supplied order. Recent path-decomposition methods, which we refer to as PPO baselines following \citet{ban2024partialorders}, address this issue by mapping a partial order into a collection of path-wise graph constraints (Figure~\ref{fig:paco-overview}, left). This yields a principled way to use partial orders, but each constraint evaluation requires one acyclicity computation per induced path, making the cost scale linearly with the number of maximal paths $|\mathcal{P}(O^-)|$. Path count depends on the topology of the prior: a total order has only one maximal path, whereas a tiered partial order can induce many while leaving some variable pairs unordered. In either case, ordering information alone does not determine which causal edges exist. When the prior has many interacting precedence relations, the induced path count grows quickly and the per-step cost becomes a bottleneck; an efficient differentiable implementation in this regime has remained underexplored.

To efficiently handle the multi-path regime, we propose PACO, Partial-order-Augmented Continuous Optimization, a masked-reachability formulation for differentiable causal discovery whose constraint value and Frechet-adjoint gradient have cost independent of the number of induced prior paths (Figure~\ref{fig:paco-overview}, right). PACO starts from the observation that the matrix exponential used in continuous DAG learning contains reachability information about the learned graph. Let $W$ be the learned weighted adjacency matrix and let $O^+$ denote the strict transitive closure of the prior partial order. PACO penalizes the reverse paths forbidden by the prior:
\[
    q_{\mathrm{PACO}}(W; O)
    =
    \left\langle (O^+)^\top, \exp(W\circ W) \right\rangle .
\]
This term is zero exactly when, for every prior order $i\prec j$, the learned graph contains no directed path from $j$ back to $i$. Combined with the standard NOTEARS acyclicity constraint $h(W)$, PACO therefore encodes graph-space partial-order compatibility through a single masked-reachability term. \citet{ban2024partialorders} already formulated partial-order compatibility through a direct reachability constraint, but adopted path decomposition after identifying computational difficulties with the direct formulation. PACO revisits this approach using masked matrix-exponential reachability, preserving the exact feasible set. The constraint value and its gradient are computed jointly via a single Frechet adjoint, with dominant matrix-function cost independent of the number of induced maximal prior paths. Path-decomposition baselines, by contrast, sum acyclicity constraints over augmented matrices of the form $W+P_p$ for each maximal path $p$; both formulations characterize the same partial-order feasible set (Section~\ref{sec:methodology}). A subsequent work \citep{ban2025ancestral} addresses path-\emph{existence} constraints; their order-guided initialization subroutine uses a truncated polynomial reachability sum, whereas PACO targets path-absence directly with a matrix exponential and Frechet-adjoint gradient.

Given this feasible-set equivalence, the central empirical question is whether PACO can preserve PPO's structural recovery accuracy in practice while delivering the predicted efficiency gains in multi-path settings. We evaluate three aspects. \emph{Accuracy}: under matched graph families, sample sizes, partial-order regimes, and dataset seeds, we compare PACO with path-decomposition baselines in structural Hamming distance (SHD), true positive rate (TPR), false discovery rate (FDR), and F1 score. \emph{Efficiency}: we evaluate whether PACO reduces wall-clock cost when the number of induced prior paths is large. \emph{Incomplete priors}: we examine how PACO's performance changes as the supplied prior covers less of the true ancestor structure; we follow \citet{ban2024partialorders} in assuming consistent priors (Section~\ref{subsec:scope}). We study these aspects through graph-level correctness results, complexity analysis, and PPO-style synthetic benchmarks.

Our contributions are:
\begin{itemize}
    \item We encode partial-order compatibility through a masked matrix-exponential reachability constraint whose value and gradient are computed jointly via a single Frechet adjoint, with dominant matrix-function cost independent of the number of induced maximal prior paths.
    \item We establish that this formulation preserves exactly the feasible DAGs admitted by path decomposition (Theorem~\ref{thm:paco-zero-set}).
    \item We evaluate accuracy, runtime, path-count scaling, and behavior under incomplete priors against NOTEARS and partial-order path-decomposition baselines.
\end{itemize}

\section{Preliminaries}
\label{sec:prelim}

\paragraph{Standing causal assumptions.}
Following the NOTEARS family \citep{zheng2018dags,zheng2020learning,bello2022dagma}, we assume the causal Markov condition and causal sufficiency (no hidden confounders) for causal interpretation. Faithfulness is not required for PACO's zero-set equivalence, gradient derivation, or complexity analysis; causal recovery depends on the underlying backbone's statistical assumptions.

\paragraph{Weighted DAG learning.}
Let $X \in \mathbb{R}^{n \times d}$ denote $n$ observations of $d$ variables. We represent a candidate causal graph by a weighted adjacency matrix $W \in \mathbb{R}^{d \times d}$, where $W_{ij}$ is nonzero when variable $i$ is used as a parent of variable $j$. The strict support graph $\operatorname{supp}(W)=\{(i,j): W_{ij}\neq 0\}$ is used in all theoretical (zero-set) statements. Empirical metrics use a thresholded support $\operatorname{supp}_\omega(W)=\{(i,j):|W_{ij}|>\omega\}$ with $\omega=0.3$, applied uniformly to PACO and all baselines, so paired comparisons and the PACO--PPO equivalence are stated under matched conventions.
For linear structural equation models, a common objective is
\[
    \ell(W;X)=\frac{1}{2n}\|X-XW\|_F^2,
\]
augmented with sparsity regularization. The learned graph must be acyclic and have zero diagonal.

\paragraph{The NOTEARS acyclicity characterization.}
For a nonnegative matrix $A \in \mathbb{R}^{d \times d}_{\geq 0}$, the diagonal entries of $A^k$ count weighted closed walks of length $k$, so $\operatorname{tr}(\exp(A))-d$ is zero iff the directed graph represented by $A$ contains no directed cycle. NOTEARS applies this result to $A=W\circ W$, yielding a smooth equality constraint for DAG learning:
\[
    h(W)
    =
    \operatorname{tr}\left(\exp(W \circ W)\right)-d.
\]
The elementwise square $W\circ W$ replaces signed weights with nonnegative magnitudes, so the walk-counting argument applies and $h(W)=0$ characterizes acyclicity.

\paragraph{Walks, paths, and the matrix exponential.}
The same series expansion underlies a complementary fact about off-diagonal entries of $\exp(M)$, used to characterize the reachability constraint introduced in Section~\ref{sec:methodology}. For nonnegative $M\in\mathbb{R}^{d\times d}_{\geq 0}$, the expansion $[\exp(M)]_{ab}=\sum_{k\geq 0}[M^k]_{ab}/k!$ has only nonnegative terms, with $[M^k]_{ab}$ counting weighted directed walks of length $k$ from $a$ to $b$ in the support graph of $M$. Hence $[\exp(M)]_{ab}>0$ iff there exists a directed walk from $a$ to $b$, equivalently a directed path.

\paragraph{Partial-order priors.}
A partial-order prior is a binary relation over variables indicating that one variable should precede another. We encode the prior as an acyclic directed graph $G_o$ with binary adjacency matrix $O \in \{0,1\}^{d \times d}$, where $O_{ij}=1$ means that $i$ is known or assumed to precede $j$. Importantly, this relation does not require the learned graph to include $i \to j$ as a causal edge. Instead, it forbids learned structures that imply the reverse precedence, namely a directed path from $j$ to $i$.

\paragraph{Compatibility with a prior order.}
We define the strict transitive closure $O^+\in\{0,1\}^{d\times d}$ by $O^+_{ij}=1$ iff $i\neq j$ and $G_o$ contains a directed path from $i$ to $j$; thus $O^+$ collects all precedence relations implied by $G_o$, excluding self-relations on the diagonal. Since $G_o$ is assumed acyclic, $O^+$ is irreflexive and represents a strict partial order. A learned graph $G_W$ is compatible with the prior order when, for every $(i,j)$ with $O^+_{ij}=1$, $G_W$ contains no directed path from $j$ to $i$; equivalently, the learned graph must not make a later variable an ancestor of an earlier variable under the supplied prior. This allows $G_W$ to add edges among variables not ordered by the prior, while ruling out edges and paths that reverse known precedence relations. The strict (off-diagonal) form of $O^+$ is essential for the masked-reachability penalty introduced in Section~\ref{sec:methodology}: a reflexive closure with $O^+_{ii}=1$ would force the penalty to include $[\exp(W\circ W)]_{ii}\geq 1$ for every $i$, making it impossible to drive to zero for any $W$.

\paragraph{Transitive reduction.}
The transitive reduction $O^-\in\{0,1\}^{d\times d}$ is the unique minimal subgraph of $G_o$ whose transitive closure equals $O^+$; equivalently, $O^-$ retains $(i,j)$ only when $G_o$ has no longer directed path from $i$ to $j$. From $O^-$ one can extract a set of maximal directed paths $\mathcal{P}(O^-)$ that together cover every relation in $O^+$. PACO operates on $O^+$ (masked reachability), whereas path-decomposition baselines operate on $\mathcal{P}(O^-)$ (one constraint per maximal path).

\paragraph{Path-decomposition baselines.}
Path-decomposition approaches, which we refer to as PPO baselines following \citet{ban2024partialorders}, first transform the prior graph into a set of paths $\mathcal{P}(O^-)$. For each path $p$, a binary path matrix $P_p\in\{0,1\}^{d\times d}$ encoding the edges of $p$ is combined with the learned adjacency matrix into a path-augmented adjacency $\mathcal{A}(W,p) = W + \tau P_p - W\circ P_p$, where $\tau>0$ is an augmentation weight: $\mathcal{A}(W,p)$ overwrites $W$ at the entries of $P_p$ with the value $\tau$ and leaves other entries unchanged \citep[Eq.~9]{ban2024partialorders}. Specialized to the matrix-exponential acyclicity used in this paper, the path-decomposition constraint takes the form
\[
    h_{\mathrm{PPO}}(W; O)
    =
    \sum_{p\in \mathcal{P}(O^-)}
    \left[
    \operatorname{tr}\left(\exp(\mathcal{A}(W,p)\circ\mathcal{A}(W,p))\right)-d
    \right].
\]
This construction is prior-aware and path-specific, but the number of matrix exponentials per evaluation scales with $|\mathcal{P}(O^-)|$. The exact value of $\tau>0$ does not affect the zero-set characterization analyzed in Section~\ref{sec:methodology}; we use $\tau=3$ throughout, matching the PPO reference implementation.

\section{Methodology}
\label{sec:methodology}

\subsection{PACO: masked reachability for partial orders}

Using the notation from Section~\ref{sec:prelim}, $W\in\mathbb{R}^{d\times d}$ is the learned adjacency, $O\in\{0,1\}^{d\times d}$ the prior, and $O^+\in\{0,1\}^{d\times d}$ its strict transitive closure with $O^+_{ij}=1 \iff i\prec j$. We assume throughout that the prior graph $G_o$ encoded by $O$ is acyclic.

PACO encodes the reverse-path prohibition implied by $i\prec j$ (Section~\ref{sec:prelim}) through the matrix exponential of $W\circ W$: by the walk-counting fact, $[\exp(W\circ W)]_{ji}>0$ exactly when $G(W)$ contains a path $j\rightsquigarrow i$, so a violation of $i\prec j$ is detected by this entry.

We define the masked reachability penalty
\[
    q_{\mathrm{PACO}}(W;O)
    =
    \left\langle (O^+)^\top, \exp(W\circ W) \right\rangle
    =
    \sum_{(i,j):O^+_{ij}=1}
    \left[\exp(W\circ W)\right]_{ji}.
\]
This penalty is inspired by Equation~8b of \citet{ban2024partialorders}, which uses the truncated series $\sum_{l=1}^d (W\circ W)^l$ in place of $\exp(W\circ W)$. Their Remark~2 identifies the cost of computing $|O^+|$ separate gradient terms as a computational limitation. We address this limitation in Section~\ref{subsec:gradient}: with the matrix-exponential form and a single Frechet-adjoint evaluation, the gradient cost is $\mathcal{O}(C_{\exp}(d)+C_{\mathrm{F}}(d)+|O^+|)$, with the dominant matrix-function terms independent of $|O^+|$ (see Section~\ref{subsec:complexity}). PACO therefore provides an efficient implementation of the direct reachability constraint.

Together with the standard NOTEARS acyclicity function
\[
    h(W)
    =
    \operatorname{tr}\left(\exp(W\circ W)\right)-d,
\]
we use the combined exact-feasibility characterization
\[
    H_{\mathrm{PACO}}(W;O,\eta)
    =
    h(W)+\eta q_{\mathrm{PACO}}(W;O),
    \qquad \eta>0.
\]
Both terms are nonnegative, so any $\eta>0$ leaves the exact feasible set unchanged: $H_{\mathrm{PACO}}(W;O,\eta)=0 \iff h(W)=0$ and $q_{\mathrm{PACO}}(W;O)=0$. In finite-tolerance optimization, however, $\eta$ rescales the relative gradient of acyclicity and prior-compatibility violations: small values can under-enforce the prior term, while large values can let the reachability term dominate the data-fit signal. Appendix~\ref{app:eta-ablation} reports a sweep over two orders of magnitude in $\eta$.

A five-variable example illustrating PPO path decomposition and PACO reverse-reachability detection is provided in Appendix~\ref{app:illustrative-example}.

\subsection{Zero-set characterization}
The following result states the exact graph-space feasible set characterized by PACO.

\begin{theorem}[PACO characterizes partial-order feasibility]
\label{thm:paco-zero-set}
Assume $O^+$ is the strict transitive closure of an acyclic partial-order prior and $\eta>0$. Then
\[
    H_{\mathrm{PACO}}(W;O,\eta)=0
\]
if and only if the learned graph $G(W)$ is acyclic and, for every $(i,j)$ with $O^+_{ij}=1$, $G(W)$ contains no directed path from $j$ to $i$.
\end{theorem}

\begin{proof}
Let $M=W\circ W$. Since $M$ is elementwise nonnegative, the NOTEARS matrix-exponential characterization gives
\[
    h(W)=0
    \quad\Longleftrightarrow\quad
    G(W) \text{ is acyclic}.
\]
Moreover, the expansion
\[
    \exp(M)=I+M+\frac{M^2}{2!}+\frac{M^3}{3!}+\cdots
\]
has only nonnegative terms. Thus $[\exp(M)]_{ab}>0$ if and only if some power $M^k$ has positive $(a,b)$ entry, which is equivalent to the existence of a directed walk, and therefore a directed path, from $a$ to $b$ in $G(W)$.

It follows that
\[
    q_{\mathrm{PACO}}(W;O)=0
\]
if and only if $[\exp(W\circ W)]_{ji}=0$ for every prior relation $i\prec j$ in $O^+$, which is equivalent to the absence of every forbidden reverse path $j\rightsquigarrow i$. Finally, $h(W)\geq0$, $q_{\mathrm{PACO}}(W;O)\geq0$, and $\eta>0$, so $H_{\mathrm{PACO}}(W;O,\eta)=0$ if and only if both $h(W)=0$ and $q_{\mathrm{PACO}}(W;O)=0$.
\end{proof}

Equivalently, PACO and the path-decomposition formulation admit the same family of feasible DAGs under any partial-order prior, differing only in how the constraint is evaluated rather than in which graphs satisfy it.

\paragraph{Applicability beyond linear $W$.}
The theorem only requires (i) a backbone acyclicity term $h$ that is nonnegative with zero set equal to acyclic graphs, and (ii) a real $d\times d$ matrix $W$ on which $\exp(W\circ W)$ is evaluated. In NOTEARS-MLP \citep{zheng2020learning}, $W$ is the first-layer column-norm matrix $W(\Theta)_{ij}=\|\theta^{(1)}_{ij}\|_2$ formed from the per-variable MLPs; in DAGMA \citep{bello2022dagma}, $h$ is the log-determinant variant but $W$ is unchanged. In both cases $W\circ W$ is nonnegative and the proof goes through unchanged.

The theorem is an exact zero-set statement; it does not imply identical optimization landscapes. PPO penalizes a violation through closed walks formed with an inserted prior path, so gradient scales depend on path count, overlap, length, and augmentation weight. PACO penalizes reverse reachability directly without inserting prior paths, distributing finite-tolerance gradient signal differently and motivating diagnostics on both recovery and runtime.

\subsection{Optimization and gradient}
\label{subsec:gradient}

We optimize $\ell(W;X)+\lambda_1\|W\|_1$ subject to $H_{\mathrm{PACO}}(W;O,\eta)=0$ and $\operatorname{diag}(W)=0$. Because $h$ and $q_{\mathrm{PACO}}$ are nonnegative, the combined $H_{\mathrm{PACO}}=h+\eta q_{\mathrm{PACO}}$ is itself a single nonnegative scalar constraint, and we solve the resulting program with a single augmented-Lagrangian block \citep{zheng2018dags}:
\[
    \mathcal{L}(W)
    =
    \ell(W;X)+\lambda_1\|W\|_1
    +
    \alpha\, H_{\mathrm{PACO}}(W;O,\eta)
    +
    \frac{\rho}{2}\, H_{\mathrm{PACO}}(W;O,\eta)^2,
\]
with dual update $\alpha \gets \alpha + \rho\, H_{\mathrm{PACO}}$. The standard positive--negative variable splitting handles the $\ell_1$ penalty under box constraints.

The gradient of $h$ takes the standard NOTEARS form $\nabla_W h(W) = 2W\circ \exp(W\circ W)^\top$. With $M=W\circ W$, the reachability gradient follows from the chain rule and the Frechet derivative of $\exp$:
\[
    \nabla_W q_{\mathrm{PACO}}(W;O)
    =
    2W\circ L_{\exp}(M^\top)\!\left((O^+)^\top\right),
\]
where $L_{\exp}(A)(E)$ denotes the Frechet derivative of $\exp$ at $A$ in direction $E$. The constraint value $q_{\mathrm{PACO}}$ and this gradient are computed jointly in a single $2d\times 2d$ matrix exponential via Higham's block-augmentation identity (Appendix~\ref{app:algorithm}, Algorithm~\ref{alg:paco-grad}).

\subsection{Relationship to path-decomposition constraints}

The path-decomposition formulation that \citet{ban2024partialorders} adopt in place of their Eq.~8b computes a transitive reduction $O^-$, extracts maximal paths $\mathcal{P}(O^-)$, and sums path-augmented acyclicity constraints of the form
\[
    h_{\mathrm{PPO}}(W;O)
    =
    \sum_{p\in\mathcal{P}(O^-)}
    h(\mathcal{A}(W,p)),
\]
where $\mathcal{A}(W,p) = W + \tau P_p - W\circ P_p$ is the path-augmented adjacency \citep[Eq.~9]{ban2024partialorders}, with $P_p$ the binary path matrix and $\tau>0$ the augmentation weight (Section~\ref{sec:prelim}).
Its zero set is the set of DAGs that satisfy the same reverse-path semantics for the prior order.

PACO targets this same exact feasible set by using masked matrix-exponential reachability rather than path-wise augmented acyclicity. Hence, under exact arithmetic and the strict support convention of Section~\ref{sec:prelim},
\[
    \{W:H_{\mathrm{PACO}}(W;O,\eta)=0\}
    =
    \{W:h_{\mathrm{PPO}}(W;O)=0\}.
\]
The equivalence is only at the level of exact feasibility. The optimization landscapes are different: PPO uses path-specific augmented acyclicity terms, while PACO uses one global reachability term masked by $(O^+)^\top$.

This also avoids the over-restriction of naively folding the prior into a single acyclicity check ($\operatorname{tr}(\exp(W\circ W+\tau O))-d$): requiring $G(W)\cup O$ to be acyclic is sufficient but not complete --- independent prior fragments can couple via learned edges into a union cycle even when no relation is reversed (\citet{ban2024partialorders}, Example~3: prior $\{(1,2),(3,4)\}$ + learned $\{(2,3),(4,1)\}$ gives a 4-cycle). PACO checks only the reverse paths in the strict transitive closure $O^+$.

\subsection{Computational complexity}
\label{subsec:complexity}

Let $C_{\exp}(d)$ denote the cost of one $d\times d$ matrix exponential and let $C_{\mathrm{F}}(d)$ denote the cost of one Frechet derivative evaluation for the matrix exponential. A path-decomposition baseline evaluates one acyclicity function and gradient per extracted path, yielding cost approximately
\[
    \mathcal{O}\!\left(|\mathcal{P}(O^-)|\,C_{\exp}(d)\right).
\]
PACO evaluates one matrix exponential for $h$ and $q_{\mathrm{PACO}}$, and one Frechet derivative for the gradient of $q_{\mathrm{PACO}}$:
\[
    \mathcal{O}\!\left(C_{\exp}(d)+C_{\mathrm{F}}(d)+|O^+|\right).
\]
The mask cost $|O^+|$ is at most $\mathcal{O}(d^2)$ and is usually dominated by the matrix-function evaluations. Asymptotically, $C_{\exp}(d)$ and $C_{\mathrm{F}}(d)$ are both $\mathcal{O}(d^3)$ via scaling-and-squaring \citep{higham2008functions}, so PACO is $\mathcal{O}(d^3)$ per outer iteration, the same asymptotic class as unconstrained NOTEARS (Table~\ref{tab:complexity}).

\begin{table}[t]
\centering
\caption{Constraint-evaluation cost for different prior-handling strategies. $C_{\exp}(d)$ and $C_{\mathrm{F}}(d)$ denote the cost of one $d{\times}d$ matrix exponential and one Frechet derivative evaluation, respectively. Path decomposition scales linearly with $|\mathcal{P}(O^-)|$, the number of induced prior paths, while PACO's dominant cost is independent of $|\mathcal{P}(O^-)|$.%
}
\label{tab:complexity}
\setlength{\tabcolsep}{5pt}
\begin{tabular}{lccc}
\toprule
Method & Prior use & Main matrix-function calls & Cost \\
\midrule
Unconstrained & none & $1$ expm & $\mathcal{O}(C_{\exp}(d))$ \\
Path-decomp. & per path & $|\mathcal{P}(O^-)|$ expm & $\mathcal{O}(|\mathcal{P}(O^-)|C_{\exp}(d))$ \\
PACO & reachability mask & $1$ expm $+$ $1$ Frechet & $\mathcal{O}(C_{\exp}(d)+C_{\mathrm{F}}(d)+|O^+|)$ \\
\bottomrule
\end{tabular}
\end{table}

PACO is not uniformly faster: when $|\mathcal{P}(O^-)|=1$ a path-wise method may be comparable or faster due to PACO's Frechet overhead. The advantage concentrates at larger path counts; the dominant cost is independent of $|O^+|$, addressing the gradient-computation concern raised by \citet{ban2024partialorders} for Eq.~8b. Appendix~\ref{app:single-chain-runtime} reports the single-chain overhead, and Section~\ref{sec:experiments} reports the multi-chain speedup.

\subsection{Scope and prior-quality assumptions}
\label{subsec:scope}

PACO operates under a consistent-prior assumption shared with \citet{ban2024partialorders}: the supplied prior $G_o$ is acyclic and its relations are a subset of true ancestor relations of the data-generating process. We consider incomplete and inconsistent priors.

\textbf{Incomplete priors.} Missing relations simply do not contribute to $O^+$, so the constraint becomes weaker but never wrong. PACO degrades gracefully to the unconstrained NOTEARS solution as the prior coverage decreases. Our single-chain experiments span chain coverage from $0\%$ to $100\%$, and our multi-chain experiments span chain count from $0$ to $10$ (Section~\ref{sec:experiments}).

\textbf{Inconsistent priors.} A wrong relation $i\prec j$ would forbid any learned directed path from $j$ back to $i$, suppressing a true causal direction. Tolerating such priors requires a softer constraint formulation (e.g., the soft edge-constraint approach of \citet{chen2025continuous}). We follow \citet{ban2024partialorders} in assuming consistent priors.

\section{Experiments}
\label{sec:experiments}

We evaluate whether PACO can match path-decomposition baselines on structural recovery while reducing constraint-evaluation cost, on synthetic settings mirroring the PPO benchmark. Three differentiable backbones are compared: linear NOTEARS \citep{zheng2018dags} matches PPO's primary setting, DAGMA \citep{bello2022dagma} tests a log-determinant acyclicity characterization, and NOTEARS-MLP \citep{zheng2020learning} tests nonlinear SEMs. Score-and-search and constraint-based methods are excluded as they do not share the continuous graph-space optimization interface.

\subsection{Experimental setup}

\paragraph{Synthetic graph families.}
We follow the synthetic-grid conventions of NOTEARS-style benchmarks \citep{zheng2018dags,zheng2020learning,ban2024partialorders}.
We generate random DAGs with $d\in\{20,30,50\}$ nodes under Erdos--Renyi (ER) and scale-free (SF) graph models. For each graph family we use expected edge-to-node ratios in $\{2,4\}$. Linear SEM experiments use Gaussian and exponential noise with sample size $n=4d$, following \citet{zheng2018dags}. Nonlinear NOTEARS-MLP experiments use the \texttt{mim} nonlinear SEM with sample size $n=20d$, following \citet{zheng2020learning}. Each configuration is repeated over $K=10$ independently seeded datasets.

\paragraph{Partial-order priors.}
We use the same two partial-order regimes as the PPO synthetic benchmark. In the single-chain regime, the prior consists of one chain with length fraction in $\{0, 0.5, 0.75, 1.0\}$, denoted \texttt{chain\_1\_0}, \texttt{chain\_1\_50}, \texttt{chain\_1\_75}, and \texttt{chain\_1\_100}. In the multi-chain regime, the chain length is fixed at $0.5d$ and the number of chains is varied in $\{0,1,2,3,5,10\}$. Zero-prior settings are used only for unconstrained baselines; nonzero prior settings are used for PACO and PPO variants.

\paragraph{Methods.}
For the linear setting, we compare NOTEARS, PACO, and PPO. For the log-determinant acyclicity setting, we compare DAGMA, PACO-DAGMA, and PPO-DAGMA, where PACO and PPO differ in whether the partial-order prior is enforced through masked reachability or path-wise constraints. For nonlinear SEMs, we compare NOTEARS-MLP, PACO-MLP, and PPO-MLP. All constrained PACO variants use the same supplied partial-order matrix as the corresponding PPO variant.

\paragraph{Metrics.}
We report SHD, TPR, FDR, F1 score, prior-order obedience (the fraction of completed runs in which the learned graph contains no path reversing any supplied prior order), and wall-clock runtime per method call.
The primary accuracy comparison is paired by dataset seed and experimental condition. The primary computational comparison is the runtime ratio between PPO-style path decomposition and PACO's masked-reachability constraint.
Detailed experimental settings and implementation details are provided in Appendix~\ref{app:complete-results}.

\begin{table}[t]
    \centering
    \caption{Aggregated synthetic results across graph types, edge densities, noise models, and seeds. Each backbone group reports the unconstrained baseline (top row, no prior) and three matched PPO/PACO pairs; bold marks the strictly better mean within a pair at the displayed precision (ties unbolded; baselines excluded). Obed = fraction of completed paired runs (80 per cell for linear NOTEARS and DAGMA; 38--40 for NOTEARS-MLP, single \texttt{mim} noise) in which the learned graph contains no path reversing the supplied prior; `---' indicates no prior. The complete benchmark with per-cell standard deviations is in Table~\ref{tab:appendix-full-synthetic}.}
    \scriptsize
    \setlength{\tabcolsep}{2pt}
    \renewcommand{\arraystretch}{0.90}
    \resizebox{\textwidth}{!}{
    \begin{tabular}{l l c c c c c c c c c c c c c c c}
      \toprule
      \multirow{2}{*}{Model} & \multirow{2}{*}{Method} &
      \multicolumn{5}{c}{$d=20$} &
      \multicolumn{5}{c}{$d=30$} &
      \multicolumn{5}{c}{$d=50$} \\
      \cmidrule(lr){3-7} \cmidrule(lr){8-12} \cmidrule(lr){13-17}
      & & SHD$\downarrow$ & TPR$\uparrow$ & FDR$\downarrow$ & F1$\uparrow$ & Obed$\uparrow$ & SHD$\downarrow$ & TPR$\uparrow$ & FDR$\downarrow$ & F1$\uparrow$ & Obed$\uparrow$ & SHD$\downarrow$ & TPR$\uparrow$ & FDR$\downarrow$ & F1$\uparrow$ & Obed$\uparrow$ \\
      \midrule
      \multirow{7}{*}{NOTEARS} & NOTEARS (no prior) & 26.20 & 0.66 & 0.13 & 0.75 & --- & 34.39 & 0.72 & 0.11 & 0.79 & --- & 52.46 & 0.75 & 0.10 & 0.82 & --- \\
      \cmidrule(lr){2-17}
       & PPO-1-chain-50 & 23.35 & 0.70 & 0.11 & 0.78 & 1.00 & 30.82 & 0.75 & 0.09 & 0.82 & 1.00 & \textbf{44.46} & 0.78 & \textbf{0.07} & \textbf{0.85} & 1.00 \\
       & PACO-1-chain-50 & \textbf{23.26} & 0.70 & 0.11 & 0.78 & 1.00 & \textbf{30.52} & 0.75 & 0.09 & 0.82 & 1.00 & 46.24 & 0.78 & 0.08 & 0.84 & 1.00 \\
      \cmidrule(lr){2-17}
       & PPO-3-chain-50 & 21.30 & 0.72 & 0.09 & 0.80 & 1.00 & 27.44 & 0.77 & 0.07 & 0.84 & 1.00 & 39.56 & 0.80 & 0.06 & 0.86 & 1.00 \\
       & PACO-3-chain-50 & \textbf{20.39} & \textbf{0.73} & \textbf{0.08} & \textbf{0.81} & 1.00 & \textbf{26.36} & 0.77 & \textbf{0.06} & \textbf{0.85} & 1.00 & \textbf{38.65} & 0.80 & \textbf{0.05} & \textbf{0.87} & 1.00 \\
      \cmidrule(lr){2-17}
       & PPO-5-chain-50 & 19.57 & 0.74 & 0.07 & 0.82 & 1.00 & 25.30 & 0.78 & 0.06 & 0.85 & 1.00 & 38.00 & 0.81 & 0.05 & 0.87 & 0.988 \\
       & PACO-5-chain-50 & \textbf{19.14} & \textbf{0.75} & 0.07 & \textbf{0.83} & 1.00 & \textbf{25.12} & 0.78 & \textbf{0.05} & \textbf{0.86} & 1.00 & \textbf{36.90} & 0.81 & 0.05 & 0.87 & \textbf{1.00} \\
      \midrule
      \multirow{7}{*}{DAGMA} & DAGMA (no prior) & 24.96 & 0.67 & 0.12 & 0.76 & --- & 31.56 & 0.73 & 0.09 & 0.81 & --- & 49.66 & 0.75 & 0.07 & 0.83 & --- \\
      \cmidrule(lr){2-17}
       & PPO-1-chain-50 & 22.94 & \textbf{0.70} & 0.10 & 0.78 & 1.00 & 32.06 & 0.74 & 0.09 & 0.81 & 1.00 & 54.08 & 0.74 & 0.09 & 0.82 & 1.00 \\
       & PACO-1-chain-50 & \textbf{22.84} & 0.69 & \textbf{0.09} & 0.78 & 1.00 & \textbf{30.20} & 0.74 & \textbf{0.08} & \textbf{0.82} & 1.00 & \textbf{48.67} & \textbf{0.75} & \textbf{0.07} & \textbf{0.83} & 1.00 \\
      \cmidrule(lr){2-17}
       & PPO-3-chain-50 & 21.48 & 0.72 & 0.09 & 0.80 & 1.00 & 28.89 & 0.75 & 0.07 & 0.83 & 1.00 & 51.00 & 0.78 & 0.08 & 0.84 & 0.988 \\
       & PACO-3-chain-50 & \textbf{20.35} & \textbf{0.73} & \textbf{0.07} & \textbf{0.81} & 1.00 & \textbf{27.12} & \textbf{0.76} & \textbf{0.06} & \textbf{0.84} & 1.00 & \textbf{41.49} & \textbf{0.79} & \textbf{0.05} & \textbf{0.86} & \textbf{1.00} \\
      \cmidrule(lr){2-17}
       & PPO-5-chain-50 & 20.11 & 0.74 & 0.07 & 0.82 & 1.00 & 27.52 & 0.76 & 0.06 & 0.84 & 1.00 & 46.12 & 0.77 & 0.08 & 0.84 & 1.00 \\
       & PACO-5-chain-50 & \textbf{19.45} & 0.74 & 0.07 & 0.82 & 1.00 & \textbf{26.02} & \textbf{0.77} & \textbf{0.05} & \textbf{0.85} & 1.00 & \textbf{39.36} & \textbf{0.80} & \textbf{0.05} & \textbf{0.87} & 1.00 \\
      \midrule
      \multirow{7}{*}{NOTEARS-MLP} & NOTEARS-MLP (no prior) & 17.90 & 0.81 & 0.14 & 0.83 & --- & 25.00 & 0.77 & 0.07 & 0.84 & --- & 43.30 & 0.73 & 0.03 & 0.83 & --- \\
      \cmidrule(lr){2-17}
       & PPO-1-chain-50 & 17.75 & 0.82 & 0.14 & 0.83 & 1.00 & 23.95 & 0.78 & 0.06 & 0.85 & 1.00 & 42.65 & 0.74 & 0.02 & 0.83 & 1.00 \\
       & PACO-1-chain-50 & \textbf{17.48} & 0.82 & 0.14 & \textbf{0.84} & 1.00 & \textbf{23.93} & 0.78 & 0.06 & 0.85 & 1.00 & 42.65 & 0.74 & 0.02 & 0.83 & 1.00 \\
      \cmidrule(lr){2-17}
       & PPO-3-chain-50 & \textbf{16.50} & 0.83 & \textbf{0.12} & 0.85 & 1.00 & 23.48 & 0.78 & 0.06 & 0.85 & 0.975 & 43.46 & 0.73 & 0.04 & 0.82 & 0.923 \\
       & PACO-3-chain-50 & 16.93 & \textbf{0.84} & 0.14 & 0.85 & 1.00 & \textbf{23.30} & \textbf{0.79} & 0.06 & 0.85 & \textbf{1.00} & \textbf{40.67} & \textbf{0.75} & \textbf{0.02} & \textbf{0.84} & \textbf{1.00} \\
      \cmidrule(lr){2-17}
       & PPO-5-chain-50 & \textbf{16.15} & \textbf{0.84} & \textbf{0.12} & 0.85 & 1.00 & 23.02 & 0.79 & \textbf{0.05} & 0.85 & 1.00 & 42.32 & 0.74 & 0.03 & 0.83 & 0.816 \\
       & PACO-5-chain-50 & 16.70 & 0.83 & 0.13 & 0.85 & 1.00 & 23.02 & 0.79 & 0.06 & 0.85 & 1.00 & \textbf{40.63} & \textbf{0.75} & \textbf{0.02} & \textbf{0.84} & \textbf{1.00} \\
      \bottomrule
    \end{tabular}
    }
    \label{tab:main-synthetic}
    \vspace{-3mm}
\end{table}

\subsection{Main synthetic results}

Table~\ref{tab:main-synthetic} reports the main synthetic comparison. On structural recovery, PACO obtains lower SHD than PPO in most cells, with improvements most pronounced for DAGMA at $d{=}50$ (e.g., DAGMA 5-chain: $46.12 \to 39.36$ at $d{=}50$). TPR is usually tied or slightly improved, indicating gains come from cleaner recovery rather than lost true positives. The closeness of PPO and PACO across all 27 multi-chain cells is consistent with Theorem~\ref{thm:paco-zero-set}: under matched priors and seeds the two methods admit the same family of feasible DAGs, while differences in selected outputs can reflect the optimization process. The unconstrained baseline rows (top of each backbone group) provide an absolute reference: both PPO and PACO generally benefit from prior integration, with the gain over baseline depending on chain count and graph size.

\begin{figure}[t]
    \centering
    \includegraphics[width=\textwidth]{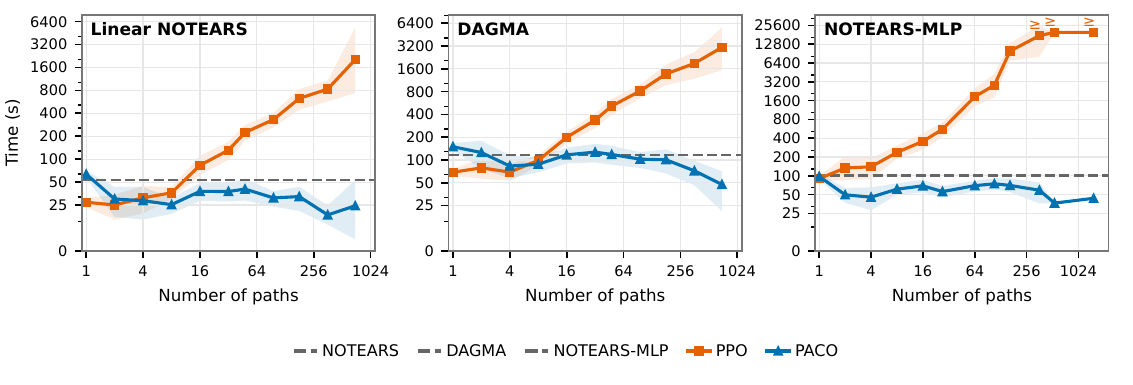}
    \caption{Runtime vs.\ empirical maximal-path count $|\mathcal{P}(O^-)|$ at $d{=}50$, with PACO (blue), PPO (orange), and the unconstrained learner (dashed). Markers and shaded bands show mean and descriptive $95\%$ bootstrap CI per path-count bin, aggregated over multi-chain priors $c\in\{1,2,3,5,10\}$, both graph models (ER, SF), edge densities, and noise models, with $10$ seeds per configuration ($400$ attempted runs/backbone for linear/DAGMA; $200$ for NOTEARS-MLP). The chain-count$\to$path-count mapping is not one-to-one: multi-chain priors generate combinatorial paths through shared closure relations.}
    \label{fig:main-runtime}
\end{figure}

Figure~\ref{fig:main-runtime} plots runtime at $d{=}50$ against the empirical maximal-path count $|\mathcal{P}(O^-)|$. For small path counts, PACO's Frechet overhead can offset its per-path savings, so it is not uniformly faster. As $|\mathcal{P}(O^-)|$ grows, PPO's path-wise acyclicity cost scales linearly while PACO's matrix-function cost remains independent of the path count. At $|\mathcal{P}(O^-)|{\approx}96$, the PPO/PACO ratio of mean runtimes is approximately $10.7\times$ for linear NOTEARS and $8.0\times$ for DAGMA; for NOTEARS-MLP it is $37.8\times$ at $|\mathcal{P}(O^-)|{\approx}108$.

The Obed column in Table~\ref{tab:main-synthetic} reports prior-order obedience: PACO satisfies the supplied prior in all completed pairs across all 27 multi-chain cells, while PPO drops below $1.00$ in 5 cells, with obedience as low as $0.816$ at $d{=}50$ for NOTEARS-MLP with 5 chains. This may reflect the optimization difficulty of jointly satisfying $|\mathcal{P}(O^-)|$ competing path-augmented constraints under finite tolerance.

\begin{figure}[ht]
\centering
\includegraphics[width=0.75\textwidth]{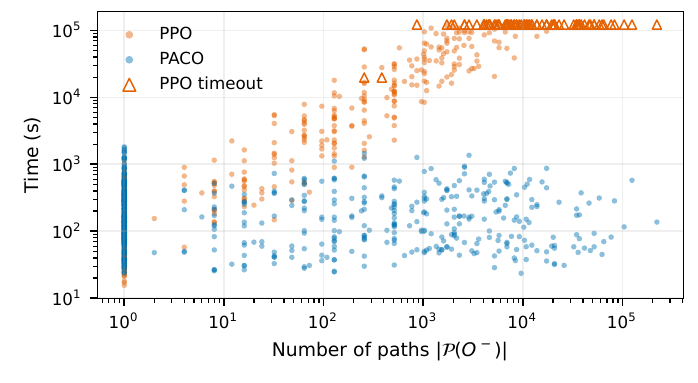}
\caption{Runtime versus empirical maximal-path count at $d=100$ across seven nonzero prior regimes (logarithmic axes). Filled points show completed PPO (orange) and PACO (blue) runs; open triangles mark PPO time limits, giving lower bounds on completion time.}
\label{fig:d100-runtime}
\end{figure}

\paragraph{Scaling to $d=100$.}
We extend the linear NOTEARS runtime comparison to $d=100$, using the same synthetic settings and prior regimes as above, with $K=10$ seeds per configuration and matched data and priors. Table~\ref{tab:d100-runtime} groups runtimes by the empirical maximal-path count $|\mathcal{P}(O^-)|$; Figure~\ref{fig:d100-runtime} shows the individual runs.

\begin{table}[ht]
\centering
\caption{Mean runtime at $d=100$ for linear NOTEARS, grouped by empirical maximal-path count. The ratio is PPO/PACO mean runtime. Means include all attempts, with time-limited runs contributing their limits; $\ge$ denotes a lower bound.}
\label{tab:d100-runtime}
\small
\setlength{\tabcolsep}{6pt}
\begin{tabular}{lrrr}
\toprule
Path count & PPO mean (s) & PACO mean (s) & Ratio \\
\midrule
1 & 196.6 & 305.3 & 0.64 \\
2--100 & 1,520.4 & 186.3 & 8.16 \\
101--1,000 & $\ge$14,152.4 & 247.5 & $\ge$57.18 \\
1,001--10,000 & $\ge$79,112.3 & 259.7 & $\ge$304.62 \\
$>10{,}000$ & $\ge$120,680.6 & 187.4 & $\ge$643.99 \\
\bottomrule
\end{tabular}

\end{table}

As at $d=50$, PACO is not uniformly faster: at $|\mathcal{P}(O^-)|=1$, mean runtime is $305.3$ seconds for PACO versus $196.6$ seconds for PPO. The PPO/PACO ratio of mean runtimes increases to $8.16\times$ for 2--100 paths and at least $643.99\times$ above $10{,}000$ paths. These results extend the computational advantage at high path counts to $d=100$, while retaining the single-chain overhead observed above.

\subsection{Real-data case study}

We evaluate PACO on the Sachs dataset \citep{sachs2005causal}, following the causal-sufficiency assumption of the benchmark in \citet{ban2024partialorders}, although protein signaling may involve unmeasured regulators. Table~\ref{tab:sachs} reports linear NOTEARS, PPO, and PACO under matched single-chain priors at $n\in\{50,100,500,853\}$ (mean $\pm$ std over $K=10$ seeded prior draws on fixed observations); we restrict the real-data study to linear NOTEARS for comparison with the benchmark of \citet{ban2024partialorders}. Chain priors follow the PPO reference implementation. At the longest 11-node chain prior, PACO improves over PPO at $n{=}500$ (SHD $14{\to}11$), $n{=}100$ (SHD $13{\to}9$, F1 $0.48{\to}0.64$), $n{=}853$ (SHD $11{\to}9$, F1 $0.44{\to}0.64$), and $n{=}50$ (SHD $20{\to}12$). For the shorter 6- and 8-node chains, the two methods show setting-dependent differences, with PACO obtaining lower mean SHD across the reported sample sizes.

\begin{table}[h]
    \centering
    \caption{Structural discovery on the Sachs protein-signaling dataset. PPO-1-$m$ and PACO-1-$m$ use the same single-chain prior over $m$ nodes; entries are mean $\pm$ std over $K=10$ seeded prior draws on fixed observations; bold values mark the strictly better mean within each matched PPO/PACO pair. Std~$=0.00$ indicates deterministic results across these repeats (priors over all $11$ nodes have no chain-selection randomness).}
    \label{tab:sachs}
    \scriptsize
    \setlength{\tabcolsep}{2pt}
    \resizebox{\textwidth}{!}{%
    \begin{tabular}{l cccc cccc cccc cccc}
        \toprule
        & \multicolumn{4}{c}{Sachs-50}
        & \multicolumn{4}{c}{Sachs-100}
        & \multicolumn{4}{c}{Sachs-500}
        & \multicolumn{4}{c}{Sachs-853} \\
        \cmidrule(lr){2-5}
        \cmidrule(lr){6-9}
        \cmidrule(lr){10-13}
        \cmidrule(lr){14-17}
        Method
        & SHD$\downarrow$ & FDR$\downarrow$ & TPR$\uparrow$ & F1$\uparrow$
        & SHD$\downarrow$ & FDR$\downarrow$ & TPR$\uparrow$ & F1$\uparrow$
        & SHD$\downarrow$ & FDR$\downarrow$ & TPR$\uparrow$ & F1$\uparrow$
        & SHD$\downarrow$ & FDR$\downarrow$ & TPR$\uparrow$ & F1$\uparrow$ \\
        \midrule
        NOTEARS
        & 24.0$\pm$0.0 & 0.75$\pm$0.00 & 0.41$\pm$0.00 & 0.31$\pm$0.00
        & 17.0$\pm$0.0 & 0.68$\pm$0.00 & 0.35$\pm$0.00 & 0.33$\pm$0.00
        & 15.0$\pm$0.0 & 0.60$\pm$0.00 & 0.35$\pm$0.00 & 0.38$\pm$0.00
        & 12.0$\pm$0.0 & 0.57$\pm$0.00 & 0.35$\pm$0.00 & 0.39$\pm$0.00 \\
        \midrule
        PPO-1-6
        & 21.5$\pm$2.2 & 0.70$\pm$0.05 & \textbf{0.43}$\pm$0.08 & 0.35$\pm$0.06
        & 15.8$\pm$2.9 & 0.63$\pm$0.06 & \textbf{0.39}$\pm$0.03 & 0.38$\pm$0.03
        & 14.6$\pm$1.5 & 0.56$\pm$0.05 & \textbf{0.39}$\pm$0.05 & \textbf{0.41}$\pm$0.04
        & 13.4$\pm$1.6 & 0.57$\pm$0.07 & \textbf{0.41}$\pm$0.06 & 0.42$\pm$0.05 \\
        PACO-1-6
        & \textbf{20.7}$\pm$1.8 & \textbf{0.67}$\pm$0.04 & 0.42$\pm$0.07 & \textbf{0.36}$\pm$0.05
        & \textbf{14.0}$\pm$1.1 & \textbf{0.58}$\pm$0.05 & 0.38$\pm$0.04 & \textbf{0.39}$\pm$0.02
        & \textbf{14.1}$\pm$0.9 & \textbf{0.55}$\pm$0.06 & 0.35$\pm$0.04 & 0.40$\pm$0.04
        & \textbf{11.7}$\pm$0.7 & \textbf{0.44}$\pm$0.09 & 0.36$\pm$0.02 & \textbf{0.44}$\pm$0.04 \\
        \midrule
        PPO-1-8
        & 21.1$\pm$2.1 & 0.70$\pm$0.04 & \textbf{0.44}$\pm$0.08 & 0.36$\pm$0.05
        & 14.1$\pm$2.0 & 0.58$\pm$0.06 & 0.42$\pm$0.07 & 0.42$\pm$0.06
        & 15.5$\pm$1.6 & 0.58$\pm$0.04 & \textbf{0.36}$\pm$0.05 & 0.39$\pm$0.04
        & 13.0$\pm$1.9 & 0.54$\pm$0.09 & 0.38$\pm$0.06 & 0.41$\pm$0.06 \\
        PACO-1-8
        & \textbf{17.5}$\pm$2.1 & \textbf{0.61}$\pm$0.07 & 0.42$\pm$0.04 & \textbf{0.40}$\pm$0.04
        & \textbf{12.4}$\pm$1.2 & \textbf{0.44}$\pm$0.14 & \textbf{0.43}$\pm$0.05 & \textbf{0.48}$\pm$0.08
        & \textbf{12.9}$\pm$0.9 & \textbf{0.42}$\pm$0.10 & 0.35$\pm$0.04 & \textbf{0.43}$\pm$0.05
        & \textbf{11.0}$\pm$1.1 & \textbf{0.35}$\pm$0.08 & 0.38$\pm$0.04 & \textbf{0.47}$\pm$0.04 \\
        \midrule
        PPO-1-11
        & 20.0$\pm$0.0 & 0.67$\pm$0.00 & 0.41$\pm$0.00 & 0.37$\pm$0.00
        & 13.0$\pm$0.0 & 0.50$\pm$0.00 & 0.47$\pm$0.00 & 0.48$\pm$0.00
        & 14.0$\pm$0.0 & 0.50$\pm$0.00 & 0.35$\pm$0.00 & 0.41$\pm$0.00
        & 11.0$\pm$0.0 & 0.40$\pm$0.00 & 0.35$\pm$0.00 & 0.44$\pm$0.00 \\
        PACO-1-11
        & \textbf{12.0}$\pm$0.0 & \textbf{0.27}$\pm$0.00 & \textbf{0.47}$\pm$0.00 & \textbf{0.57}$\pm$0.00
        & \textbf{9.0}$\pm$0.0 & \textbf{0.00}$\pm$0.00 & 0.47$\pm$0.00 & \textbf{0.64}$\pm$0.00
        & \textbf{11.0}$\pm$0.0 & \textbf{0.12}$\pm$0.00 & \textbf{0.41}$\pm$0.00 & \textbf{0.56}$\pm$0.00
        & \textbf{9.0}$\pm$0.0 & \textbf{0.00}$\pm$0.00 & \textbf{0.47}$\pm$0.00 & \textbf{0.64}$\pm$0.00 \\
        \bottomrule
    \end{tabular}%
    }
\end{table}

\section{Limitations}
\label{sec:limitations}

PACO has three main limitations. First, PACO inherits the consistent-prior assumption of \citet{ban2024partialorders} (Section~\ref{subsec:scope}): $G_o$ must be acyclic with relations forming a subset of true ancestors; wrong-direction priors can suppress true causal directions. Second, PACO assumes causal sufficiency (no latent confounders), shared with the NOTEARS family; extending masked reachability to settings with latent confounders (e.g., maximal ancestral graphs) is left to future work. Third, PACO is not uniformly faster than path decomposition: at $|\mathcal{P}(O^-)|=1$, the observed runtime overhead is bounded (${\le}2.51\times$ at $d=50$; Appendix~\ref{app:single-chain-runtime}), so PACO's advantage concentrates in multi-chain priors.

\clearpage
\begin{ack}
This research includes computations using the computational cluster
Katana supported by Research Technology Services at UNSW Sydney.
The authors declare no competing interests.
\end{ack}

\bibliographystyle{plainnat}
\bibliography{ref}

\newpage
\appendix
\section{Related Work}

\paragraph{Differentiable causal discovery.}
NOTEARS \citep{zheng2018dags} reformulates DAG learning as a continuous constrained optimization problem with a smooth matrix-exponential acyclicity constraint. Identifiability in purely observational linear-Gaussian settings requires additional assumptions, such as equal error variances \citep{chen2019causal}. Extensions cover nonlinear structural equation models \citep{zheng2020learning,lachapelle2019gradient}, likelihood-based variants \citep{ng2020role}, alternative acyclicity functions \citep{yu2019daggnn,bello2022dagma}, refinements addressing numerical robustness \citep{wei2020dags}, extensions to interventional data \citep{brouillard2020differentiable}, and Bayesian variational approaches \citep{cundy2021bcd}; see \citet{vowels2022d} for a survey. PACO inherits this matrix-exponential machinery and repurposes it to encode partial-order reachability restrictions.

\paragraph{Causal discovery with prior knowledge.}
Prior knowledge has long been used to restrict graph search \citep{meek1995causal}. Score-and-search and constraint-based methods accept forbidden / required edges, temporal orderings, and path-level ancestor constraints \citep{borboudakis2012incorporating,andrews2020completeness,hyttinen2014constraint,verny2017learning}. In differentiable structure learning, edge-level priors are integrated through soft constraints \citep{chen2025continuous}. Partial-order priors are harder: they encode a path-level property---no learned graph may make a later variable an ancestor of an earlier one---that edge-level constraints cannot directly express without reducing the prior to many local constraints or losing path-level completeness \citep{ban2024partialorders}.

\paragraph{Partial orders in differentiable structure learning.}
\citet{ban2024partialorders} formulated partial-order compatibility through a direct reachability constraint, but adopted path decomposition because of concerns about the cost of direct gradient computation. Their path-wise formulation imposes one prior-aware acyclicity constraint per maximal path, so its evaluation cost scales with the path count. PACO revisits the direct formulation using masked matrix-exponential reachability, preserving the same exact feasible set. The constraint value and its gradient are computed jointly via a single Frechet adjoint, with dominant matrix-function cost independent of the number of induced maximal prior paths. A subsequent work \citep{ban2025ancestral} addresses path-\emph{existence} constraints and reuses the partial-order absence construction via a truncated polynomial $\sum_{k=1}^{d}|W|^k$; PACO targets the absence problem directly, replacing the polynomial sum with the matrix exponential and a single Frechet-adjoint gradient. Since \citet{ban2025ancestral} solves a complementary path-existence problem rather than the partial-order path-absence benchmark we study, we compare against \citet{ban2024partialorders} as the direct absence-constraint baseline. Related orderings appear in dynamic / time-series settings, where temporal precedence is enforced lag-by-lag \citep{pamfil2020dynotears}.

\paragraph{Computational efficiency of acyclicity constraints.}
Prior efficiency directions include alternative acyclicity characterizations \citep{bello2022dagma} and search-space reduction via super-structure learning \citep{ma2026efficient}. PACO addresses a third dimension: the path-count scaling of prior-order methods. It replaces path enumeration with a single global reachability term whose gradient is computed via the block-augmentation identity of \citet{al2009computing}, so its dominant matrix-function cost does not scale linearly with the number of maximal prior paths; the only $|O^+|$-dependent term is a linear-time mask accumulation. Masked gradient updates have also been used to enforce structural constraints \citep{ng2022masked}; PACO's mask is structural and applied to reachability entries rather than to gradient updates.

\section{Illustrative Example}
\label{app:illustrative-example}
Consider five variables with prior relations $1\prec 3$, $2\prec 3$, and $3\prec 5$, encoded by $O_{13}=O_{23}=O_{35}=1$ and all other entries zero. Node $4$ is not ordered by the prior. No prior edge is redundant, so $O^-=O$; the strict transitive closure $O^+$ additionally includes $1\prec 5$ and $2\prec 5$. PPO evaluates a path-augmented acyclicity constraint for each maximal prior path, $(1,3,5)$ and $(2,3,5)$. For PACO, let $E=\exp(W\circ W)$, where, for $i\neq j$, $E_{ji}>0$ exactly when the learned graph contains a directed path from $j$ to $i$. The five relations in $O^+$ therefore select five reverse-reachability entries:
\[
    q_{\mathrm{PACO}}(W;O)=E_{31}+E_{51}+E_{32}+E_{52}+E_{53}.
\]
For example, the learned path $5\to 4\to 1$ violates $1\prec 5$, making $E_{51}>0$ even without a direct edge $5\to 1$. PPO detects the same violation because augmenting the learned graph with the prior path $(1,3,5)$ creates the cycle $1\to 3\to 5\to 4\to 1$ in the graph used for the acyclicity check. This augmentation does not require the learned graph to contain the prior edges. In particular, $1\prec 3$ forbids a reverse path $3\rightsquigarrow 1$ but requires neither an edge nor a path from $1$ to $3$.

\section{PACO Algorithm}
\label{app:algorithm}

This appendix presents the full algorithmic specification of PACO under a NOTEARS-style augmented-Lagrangian outer loop. The same template applies to the linear, DAGMA, and NOTEARS-MLP backbones; the only backbone-specific changes are the data-fit loss $\ell(W;X)$, the choice of acyclicity term $h(W)$, and the interpretation of $W$ (a real adjacency for linear/DAGMA; the first-layer column-norm matrix $W(\Theta)_{ij}=\|\theta^{(1)}_{ij}\|_2$ for NOTEARS-MLP, see Section~\ref{sec:methodology}).

\paragraph{Inputs.} Data matrix $X \in \mathbb{R}^{n\times d}$, prior order matrix $O \in \{0,1\}^{d\times d}$ (assumed acyclic), $\ell_1$ regularization weight $\lambda_1>0$, edge threshold $\omega>0$, reachability penalty weight $\eta>0$ (we use $\eta=1$; see Appendix~\ref{app:eta-ablation}), penalty inflation factor $\beta>1$ (we use $\beta=10$), maximum penalty $\rho_{\max}$, and convergence tolerance $\epsilon_H$.

\paragraph{Outputs.} Learned weighted adjacency $W \in \mathbb{R}^{d\times d}$ and its thresholded support $\operatorname{supp}_\omega(W)=\{(i,j):|W_{ij}|>\omega\}$.

\begin{algorithm}[t]
\caption{PACO: Partial-order-Augmented Continuous Optimization}
\label{alg:paco}
\begin{algorithmic}[1]
\Require Data $X$, prior $O$, hyperparameters $\lambda_1, \omega, \eta, \beta, \rho_{\max}, \epsilon_H$
\State Verify $G_o = \operatorname{supp}(O)$ is acyclic; if not, abort with an error
\State Compute the strict transitive closure
\Statex \hspace{2.6em} $O^+ \gets \mathbb{I}\!\left(\sum_{k=1}^{d} O^k > 0\right)$
\State Form the binary mask $B \gets (O^+)^\top$ once
\State Initialize $W \gets 0$, $\alpha \gets 0$, $\rho \gets 1$, $H_{\mathrm{old}} \gets \infty$
\State Define $H(W) = h(W) + \eta\, q_{\mathrm{PACO}}(W;O)$
\For{$t=1,\ldots,100$}
    \While{$\rho < \rho_{\max}$}
        \State \textbf{Inner solve.} Obtain $W_{\mathrm{new}}$ via L-BFGS-B, initialized at $W$, on
        \Statex \hspace{2.6em} $\mathcal{L}(W) = \ell(W;X) + \lambda_1\|W\|_1 + \alpha\, H(W) + \tfrac{\rho}{2}\, H(W)^2$
        \Statex \hspace{2.6em} with the analytic gradient $\nabla_W H = \nabla_W h + \eta\, \nabla_W q_{\mathrm{PACO}}$ (Algorithm~\ref{alg:paco-grad}).
        \State Compute $H_{\mathrm{new}} \gets H(W_{\mathrm{new}})$
        \If{$H_{\mathrm{new}} \le 0.25H_{\mathrm{old}}$}
            \State \textbf{break}
        \EndIf
        \State $\rho \gets \beta\rho$
    \EndWhile
    \State $W \gets W_{\mathrm{new}}$, $H_{\mathrm{old}} \gets H_{\mathrm{new}}$
    \State \textbf{Dual update.} $\alpha \gets \alpha + \rho H_{\mathrm{new}}$
    \If{$H_{\mathrm{new}} \le \epsilon_H$ \textbf{or} $\rho \ge \rho_{\max}$}
        \State \textbf{break}
    \EndIf
\EndFor
\State \Return $W$ and $\operatorname{supp}_\omega(W) = \{(i,j) : |W_{ij}| > \omega\}$
\end{algorithmic}
\end{algorithm}

\subsection*{Computing $q_{\mathrm{PACO}}$ and its Gradient}

The constraint value $q_{\mathrm{PACO}}(W;O) = \langle B, \exp(W\circ W) \rangle$ and its gradient $\nabla_W q_{\mathrm{PACO}}$ are obtained from a single $2d\times 2d$ matrix exponential, exploiting Higham's block-augmentation identity for the Frechet derivative of $\exp(\cdot)$:
\[
    \exp\!\begin{pmatrix} A & E \\ 0 & A \end{pmatrix}
    =
    \begin{pmatrix}
    \exp(A) & L_{\exp}(A)(E) \\
    0 & \exp(A)
    \end{pmatrix},
\]
where $L_{\exp}(A)(E)$ denotes the Frechet derivative at $A$ in direction $E$. Setting $A = M^\top$ with $M = W\circ W$ and $E = B$ yields both $\exp(M^\top)$ (for the constraint value) and $L_{\exp}(M^\top)(B)$ (the Frechet adjoint that drives the gradient) in one call.

\begin{algorithm}[t]
\caption{$q_{\mathrm{PACO}}$ and gradient via single Frechet adjoint}
\label{alg:paco-grad}
\begin{algorithmic}[1]
\Require Weighted adjacency $W$, mask $B = (O^+)^\top$
\State $M \gets W \circ W$
\State Form the $2d\times 2d$ block matrix
\Statex \hspace{2.6em} $\widetilde{M} \gets \begin{pmatrix} M^\top & B \\ 0 & M^\top \end{pmatrix}$
\State Compute $E \gets \exp(\widetilde{M})$ once via scaling-and-squaring \Comment{single matrix exponential}
\State Read off $E_{11} \gets$ upper-left $d\times d$ block, $E_{12} \gets$ upper-right $d\times d$ block
\Statex \hspace{2.6em} $E_{11} = \exp(M^\top)$, \quad $E_{12} = L_{\exp}(M^\top)(B)$
\State $q_{\mathrm{PACO}}(W;O) \gets \langle B, E_{11}^\top \rangle$ \Comment{$\exp(M^\top)^\top = \exp(M)$}
\State $\nabla_W q_{\mathrm{PACO}}(W;O) \gets 2\, W \circ E_{12}$ \Comment{chain rule through $M=W\circ W$}
\State \Return $q_{\mathrm{PACO}}(W;O)$ and $\nabla_W q_{\mathrm{PACO}}(W;O)$
\end{algorithmic}
\end{algorithm}

\paragraph{Cost summary.} Algorithm~\ref{alg:paco-grad} performs exactly one matrix exponential of size $2d\times 2d$ per outer iteration, jointly returning the constraint value $\exp(M^\top)$ and the Frechet adjoint $L_{\exp}(M^\top)(B)$; the total per-iteration cost is $\mathcal{O}(C_{\exp}(d) + C_{\mathrm{F}}(d) + |O^+|)$ for the value-and-gradient computation, matching the bound stated in Section~\ref{subsec:complexity}. The matrix-function cost is independent of the number of order pairs $|O^+|$ in the prior closure; $|O^+|$ enters only through the linear-time mask construction. This refines the per-pair gradient cost estimated by \citet{ban2024partialorders} (their Remark~2) and is the algorithmic basis for the runtime advantage of PACO over path decomposition reported in Section~\ref{sec:experiments}.

\paragraph{Default hyperparameters.} Throughout the experiments we use $\lambda_1=0.3$, $\omega=0.3$, $\eta=1$, $\beta=10$, $\rho_{\max}=10^{16}$, $\epsilon_H=10^{-8}$. The augmented-Lagrangian loop uses a maximum of $100$ outer iterations, with the standard NOTEARS positive--negative variable splitting to handle the $\ell_1$ penalty under box constraints.

\section{Sensitivity to the Reachability Penalty Weight \texorpdfstring{$\eta$}{eta}}
\label{app:eta-ablation}

The combined PACO constraint $H_{\mathrm{PACO}}(W;O,\eta)=h(W)+\eta\,q_{\mathrm{PACO}}(W;O)$ introduces a single hyperparameter $\eta>0$ that controls the relative scale of the masked-reachability penalty against the standard NOTEARS acyclicity term. As shown in the zero-set characterization (Section~\ref{sec:methodology}), the exact feasible set is independent of $\eta$ for any $\eta>0$; in finite-tolerance optimization, however, $\eta$ shifts the relative gradient magnitudes of the two terms and can affect convergence behavior. This appendix reports a sensitivity sweep over $\eta\in\{0.1, 0.3, 1.0, 3.0, 10.0\}$ (two orders of magnitude) under linear NOTEARS, matched to the multi-chain grid of Section~\ref{sec:experiments}.

\paragraph{Setup.}
We use the same data-generation pipeline as the main multi-chain experiments: linear SEM with Gaussian and exponential noise, ER and SF graphs, $K=10$ seeded datasets per cell, and prior chains $\texttt{chain\_X\_50}$ for $X\in\{1, 3, 5, 10\}$. Because edge density $s$ changes structural-recovery and runtime scales, we report $s{=}2$ and $s{=}4$ in separate tables; each $(\eta, d, X, s)$ cell aggregates $2\text{ noise}\times 2\text{ graph}\times K = 40$ paired runs. All other PACO hyperparameters ($\lambda_1=0.3$, edge threshold $\omega=0.3$) are held fixed.

\paragraph{Results.}
\begin{itemize}
    \item \textbf{Structural recovery is insensitive to $\eta$.} Within every $(d, X, s)$ cell mean SHD spans at most $3.60$ across the full $100\times$ range of $\eta$ (Tables~\ref{tab:eta-shd-d2} and~\ref{tab:eta-shd-d4}); within-row variation is well under one standard deviation. Mean TPR and FDR vary by at most $0.016$ and $0.018$, respectively.
    \item \textbf{Prior-order obedience is uniform at $1.00$.} PACO satisfies the supplied prior in all $40$ paired runs at every $\eta$, $d$, $X$, and $s$ tested.
    \item \textbf{Runtime grows monotonically at large $\eta$ in low-path-count regimes.} Single-chain runtime at $d=50$, $s=2$ rises from $30.1$\,s ($\eta=1$) to $44.9$\,s ($\eta=10$), and at $s=4$ from $98.5$\,s to $127.5$\,s (Tables~\ref{tab:eta-runtime-d2} and~\ref{tab:eta-runtime-d4}); the trend is consistent across single-chain rows but the magnitudes lie within one standard deviation per cell. In high-chain-count regimes the trend can reverse: at $d=50$, $s=2$ with $10$ chains, runtime decreases from $10.22$\,s ($\eta=0.1$) to $8.76$\,s ($\eta=10$).
\end{itemize}

These observations support a default of $\eta=1$, which sits in the middle of the relatively stable SHD region and avoids the single-chain runtime increase at the upper end of the sweep.

\begin{table}[h]
\centering
\caption{SHD (lower is better) at edge density $s{=}2$, mean$\pm$std over $40$ paired runs per cell ($2$ noise $\times$ $2$ graph $\times$ $K{=}10$ seeds).}
\label{tab:eta-shd-d2}
\scriptsize
\setlength{\tabcolsep}{3pt}
\begin{tabular}{cc ccccc}
\toprule
$d$ & chains & $\eta=0.1$ & $\eta=0.3$ & $\eta=1.0$ & $\eta=3.0$ & $\eta=10.0$ \\
\midrule
\multirow{4}{*}{20} &  1 & 10.65$\pm$5.62 & 11.00$\pm$6.27 & 10.88$\pm$6.12 & 10.90$\pm$5.93 & 11.18$\pm$6.25 \\
                    &  3 &  9.93$\pm$5.50 &  10.18$\pm$5.86 &  9.70$\pm$4.93 &  9.55$\pm$4.78 &  9.30$\pm$4.65 \\
                    &  5 &  8.72$\pm$4.44 &  9.07$\pm$4.98 &  8.62$\pm$4.23 &  8.62$\pm$4.23 &  8.60$\pm$4.21 \\
                    & 10 &  8.68$\pm$4.33 &  8.70$\pm$4.33 &  8.72$\pm$4.31 &  8.32$\pm$3.89 &  8.32$\pm$3.90 \\
\midrule
\multirow{4}{*}{30} &  1 & 12.78$\pm$6.40 & 13.40$\pm$7.61 & 12.90$\pm$6.49 & 12.45$\pm$5.86 & 12.40$\pm$6.56 \\
                    &  3 & 11.45$\pm$5.05 & 11.07$\pm$4.72 & 10.93$\pm$4.82 & 10.72$\pm$4.31 & 10.20$\pm$4.12 \\
                    &  5 & 10.28$\pm$4.85 & 10.28$\pm$4.74 & 10.03$\pm$4.06 & 10.00$\pm$4.06 & 10.00$\pm$4.08 \\
                    & 10 & 10.03$\pm$4.02 & 10.00$\pm$3.95 & 10.05$\pm$3.94 & 10.03$\pm$3.95 & 10.05$\pm$3.94 \\
\midrule
\multirow{4}{*}{50} &  1 & 18.80$\pm$8.01 & 18.70$\pm$7.90 & 19.32$\pm$8.62 & 19.23$\pm$9.11 & 18.88$\pm$9.15 \\
                    &  3 & 16.55$\pm$6.85 & 16.57$\pm$6.94 & 16.07$\pm$5.98 & 16.32$\pm$6.15 & 16.12$\pm$5.81 \\
                    &  5 & 16.68$\pm$7.16 & 17.25$\pm$7.67 & 16.40$\pm$6.57 & 16.43$\pm$6.45 & 16.20$\pm$6.78 \\
                    & 10 & 15.65$\pm$5.65 & 15.70$\pm$5.68 & 15.65$\pm$5.60 & 15.65$\pm$5.65 & 15.68$\pm$5.60 \\
\bottomrule
\end{tabular}
\end{table}

\begin{table}[h]
\centering
\caption{SHD at edge density $s{=}4$, mean$\pm$std over $40$ paired runs per cell.}
\label{tab:eta-shd-d4}
\scriptsize
\setlength{\tabcolsep}{3pt}
\begin{tabular}{cc ccccc}
\toprule
$d$ & chains & $\eta=0.1$ & $\eta=0.3$ & $\eta=1.0$ & $\eta=3.0$ & $\eta=10.0$ \\
\midrule
\multirow{4}{*}{20} &  1 & 35.48$\pm$11.63 & 36.40$\pm$12.87 & 35.65$\pm$13.36 & 36.27$\pm$13.14 & 35.80$\pm$12.23 \\
                    &  3 & 32.17$\pm$10.65 & 32.27$\pm$10.97 & 31.07$\pm$9.26 & 31.00$\pm$9.30 & 30.77$\pm$8.64 \\
                    &  5 & 30.10$\pm$7.77 & 30.10$\pm$7.72 & 29.65$\pm$7.41 & 29.27$\pm$7.53 & 29.05$\pm$7.79 \\
                    & 10 & 28.95$\pm$8.22 & 28.73$\pm$7.81 & 28.68$\pm$7.73 & 28.73$\pm$7.71 & 28.80$\pm$7.81 \\
\midrule
\multirow{4}{*}{30} &  1 & 47.67$\pm$16.13 & 48.48$\pm$16.66 & 48.15$\pm$16.36 & 50.38$\pm$17.32 & 50.27$\pm$17.34 \\
                    &  3 & 42.52$\pm$11.08 & 42.33$\pm$10.95 & 41.80$\pm$9.10 & 42.17$\pm$10.17 & 42.02$\pm$9.52 \\
                    &  5 & 39.52$\pm$8.23 & 39.58$\pm$8.36 & 40.23$\pm$8.42 & 40.05$\pm$8.48 & 40.02$\pm$8.41 \\
                    & 10 & 39.70$\pm$8.63 & 39.23$\pm$7.93 & 39.25$\pm$7.94 & 39.20$\pm$8.05 & 38.98$\pm$7.94 \\
\midrule
\multirow{4}{*}{50} &  1 & 70.22$\pm$23.01 & 71.65$\pm$26.16 & 73.15$\pm$28.40 & 72.12$\pm$26.21 & 72.40$\pm$24.89 \\
                    &  3 & 60.77$\pm$16.99 & 61.25$\pm$18.17 & 61.23$\pm$17.26 & 59.67$\pm$15.91 & 57.65$\pm$12.76 \\
                    &  5 & 57.67$\pm$11.70 & 57.17$\pm$11.51 & 57.40$\pm$11.54 & 58.05$\pm$10.96 & 56.80$\pm$10.68 \\
                    & 10 & 53.90$\pm$9.81 & 53.85$\pm$9.77 & 53.85$\pm$9.74 & 53.77$\pm$9.81 & 53.83$\pm$9.86 \\
\bottomrule
\end{tabular}
\end{table}

\begin{table}[h]
\centering
\caption{Wall-clock runtime per PACO call (seconds) at edge density $s{=}2$, mean$\pm$std over $40$ paired runs per cell.}
\label{tab:eta-runtime-d2}
\scriptsize
\setlength{\tabcolsep}{3pt}
\begin{tabular}{cc ccccc}
\toprule
$d$ & chains & $\eta=0.1$ & $\eta=0.3$ & $\eta=1.0$ & $\eta=3.0$ & $\eta=10.0$ \\
\midrule
\multirow{4}{*}{20} &  1 &  5.59$\pm$10.24 &  5.35$\pm$10.88 &  5.25$\pm$9.29 &  6.43$\pm$11.28 &  8.00$\pm$12.14 \\
                    &  3 &  2.81$\pm$2.60 &  2.47$\pm$2.09 &  2.48$\pm$2.19 &  2.77$\pm$2.28 &  3.17$\pm$2.34 \\
                    &  5 &  2.44$\pm$2.34 &  2.15$\pm$1.94 &  2.07$\pm$1.98 &  2.21$\pm$2.32 &  2.33$\pm$1.94 \\
                    & 10 &  2.11$\pm$1.60 &  1.85$\pm$1.33 &  1.77$\pm$1.44 &  1.72$\pm$1.23 &  1.74$\pm$1.25 \\
\midrule
\multirow{4}{*}{30} &  1 &  8.83$\pm$9.55 &  8.46$\pm$8.88 & 8.74$\pm$8.93 & 11.61$\pm$14.81 & 13.72$\pm$12.99 \\
                    &  3 &  4.75$\pm$4.00 &  4.19$\pm$3.42 &  4.19$\pm$3.13 &  4.86$\pm$3.66 &  6.01$\pm$4.26 \\
                    &  5 &  3.69$\pm$2.99 &  3.31$\pm$2.54 &  3.27$\pm$2.55 &  3.54$\pm$2.57 &  3.96$\pm$2.99 \\
                    & 10 &  3.40$\pm$2.79 &  2.96$\pm$2.35 &  2.81$\pm$2.15 &  2.82$\pm$2.14 &  2.81$\pm$2.22 \\
\midrule
\multirow{4}{*}{50} &  1 & 28.98$\pm$21.92 & 26.79$\pm$20.25 & 30.12$\pm$23.50 & 35.84$\pm$25.63 & 44.94$\pm$31.92 \\
                    &  3 & 13.89$\pm$8.06 & 13.13$\pm$7.63 & 13.82$\pm$7.91 & 16.75$\pm$10.38 & 20.17$\pm$9.80 \\
                    &  5 & 11.46$\pm$7.17 & 10.41$\pm$6.12 & 10.57$\pm$6.06 & 11.36$\pm$6.12 & 12.56$\pm$6.37 \\
                    & 10 & 10.22$\pm$7.18 & 9.25$\pm$6.27 & 8.87$\pm$5.66 & 8.82$\pm$5.45 & 8.76$\pm$6.09 \\
\bottomrule
\end{tabular}
\end{table}

\begin{table}[h]
\centering
\caption{Wall-clock runtime per PACO call (seconds) at edge density $s{=}4$, mean$\pm$std over $40$ paired runs per cell.}
\label{tab:eta-runtime-d4}
\scriptsize
\setlength{\tabcolsep}{3pt}
\begin{tabular}{cc ccccc}
\toprule
$d$ & chains & $\eta=0.1$ & $\eta=0.3$ & $\eta=1.0$ & $\eta=3.0$ & $\eta=10.0$ \\
\midrule
\multirow{4}{*}{20} &  1 & 13.97$\pm$17.10 & 13.36$\pm$14.69 & 13.07$\pm$13.64 & 14.97$\pm$16.12 & 18.37$\pm$16.95 \\
                    &  3 &  8.75$\pm$6.90 &  7.94$\pm$5.94 &  8.57$\pm$7.87 &  8.34$\pm$5.79 &  9.27$\pm$5.97 \\
                    &  5 &  7.61$\pm$5.22 &  7.13$\pm$5.85 &  8.46$\pm$12.96 &  6.68$\pm$4.60 &  7.03$\pm$4.48 \\
                    & 10 &  7.68$\pm$5.62 &  6.54$\pm$4.45 &  6.17$\pm$4.33 &  6.00$\pm$4.07 &  6.04$\pm$4.17 \\
\midrule
\multirow{4}{*}{30} &  1 & 21.84$\pm$16.46 & 21.23$\pm$17.79 & 23.21$\pm$17.49 & 30.70$\pm$25.43 & 34.64$\pm$22.67 \\
                    &  3 & 14.61$\pm$8.47 & 14.43$\pm$9.46 & 15.48$\pm$11.13 & 15.89$\pm$8.28 & 18.86$\pm$10.12 \\
                    &  5 & 12.66$\pm$7.58 & 11.38$\pm$5.89 & 11.59$\pm$6.45 & 11.71$\pm$6.28 & 12.75$\pm$7.30 \\
                    & 10 & 12.06$\pm$7.20 & 11.11$\pm$6.06 & 10.49$\pm$5.91 & 10.29$\pm$5.40 & 9.92$\pm$5.03 \\
\midrule
\multirow{4}{*}{50} &  1 & 81.17$\pm$65.79 & 82.41$\pm$68.06 & 98.50$\pm$75.72 & 106.14$\pm$74.05 & 127.46$\pm$82.64 \\
                    &  3 & 53.22$\pm$34.18 & 52.11$\pm$34.66 & 54.75$\pm$35.37 & 57.37$\pm$34.85 & 61.60$\pm$29.89 \\
                    &  5 & 47.08$\pm$29.06 & 44.74$\pm$26.40 & 44.53$\pm$23.46 & 46.90$\pm$24.81 & 49.57$\pm$24.12 \\
                    & 10 & 43.39$\pm$27.81 & 40.84$\pm$24.92 & 40.29$\pm$24.83 & 39.56$\pm$23.49 & 37.29$\pm$21.60 \\
\bottomrule
\end{tabular}
\end{table}

\paragraph{SHD sensitivity to $\eta$.}
The convergence of the augmented-Lagrangian outer loop drives both $h(W)$ and $q_{\mathrm{PACO}}(W;O)$ to numerical zero (absolute final values $\lesssim 1.2\times10^{-13}$ across all $\eta$ tested), so the inner solver reaches a numerically feasible point for every tested $\eta$. What $\eta$ controls is the gradient-scale balance during the early outer iterations; in this multi-chain regime the inner subproblem has enough optimization budget that the final feasible point is reached for every $\eta$ in $[0.1, 10]$. The relatively stable SHD pattern is consistent with the zero-set characterization in Section~\ref{sec:methodology} and suggests that the augmented-Lagrangian implementation does not require careful $\eta$ tuning in the tested settings.

\paragraph{Runtime trade-off.}
The mild runtime increase at large $\eta$ in single-chain settings may reflect two effects in the augmented-Lagrangian outer loop: (i) when $\eta$ is large the reachability term can dominate the gradient early on, slowing the descent on the data-fit objective and prolonging the inner L-BFGS solve; (ii) larger $\eta$ values can require more outer iterations to balance the dual updates of the two penalties. Conversely, in high-path-count settings the prior already strongly constrains the feasible region, so a larger $\eta$ can shorten the feasible-set search. Across the range explored, the largest within-cell ratio of maximum to minimum mean runtime is approximately $1.68\times$.

\paragraph{Default and recommendation.}
We adopt $\eta=1$ throughout the main experiments, motivated by (a) relatively stable SHD, (b) moderate runtime in the sweep, and (c) symmetric scale between $h$ and $q_{\mathrm{PACO}}$ in the absence of dataset-specific calibration. For users running PACO at very high $|\mathcal{P}(O^-)|$ where wall-clock matters, $\eta\in[0.3, 1]$ often gives low runtime with comparable structural recovery.

\section{Single-Chain Runtime Comparison}
\label{app:single-chain-runtime}

The complexity analysis in Section~\ref{sec:methodology} predicts that, in single-chain prior settings (\(|\mathcal{P}(O^-)|=1\)), the constant-factor overhead of PACO's $2d\times 2d$ Frechet block exponential can outweigh the savings of avoiding per-path acyclicity evaluations. This appendix verifies that prediction and quantifies the magnitude across the three backbones used in the main experiments.

\paragraph{Setup.}
We report wall-clock runtime per call (seconds) under single-chain priors $\texttt{chain\_1\_p}$ with $p\in\{50,75,100\}$ encoding the fraction of $d$ nodes covered. Edge density $s$ affects runtime, so we report $s{=}2$ and $s{=}4$ in separate tables. Each $(s, d, \text{chain length})$ cell aggregates $K{=}10$ seeds across $2$ noise $\times$ $2$ graph configurations for linear NOTEARS and DAGMA ($n{=}40$ per cell), and across $1$ noise $\times$ $2$ graph configurations for NOTEARS-MLP ($n{=}20$ per cell). Cells report PPO and PACO mean$\pm$std and the per-cell ratio of means.

\begin{table}[h]
\centering
\caption{Single-chain runtime (seconds) at edge density $s{=}2$. PPO and PACO entries are mean$\pm$std; the Ratio column is PACO/PPO (values $>1$ mean PACO is slower in absolute terms, the constant-factor Frechet overhead predicted in Section~\ref{sec:methodology}).}
\label{tab:single-chain-runtime-d2}
\scriptsize
\setlength{\tabcolsep}{2.5pt}
\resizebox{\textwidth}{!}{%
\begin{tabular}{ll ccc ccc ccc}
\toprule
& & \multicolumn{3}{c}{$d=20$} & \multicolumn{3}{c}{$d=30$} & \multicolumn{3}{c}{$d=50$} \\
\cmidrule(lr){3-5}\cmidrule(lr){6-8}\cmidrule(lr){9-11}
Backbone & Chain length & PPO & PACO & Ratio & PPO & PACO & Ratio & PPO & PACO & Ratio \\
\midrule
\multirow{3}{*}{Linear NOTEARS}
  & \texttt{chain\_1\_50}  &  1.73$\pm$2.18 &  4.27$\pm$5.18 & 2.47 &  3.58$\pm$3.92 &  7.90$\pm$9.07 & 2.21 & 16.06$\pm$16.19 &  29.37$\pm$28.26 & 1.83 \\
  & \texttt{chain\_1\_75}  &  1.13$\pm$0.83 &  2.66$\pm$2.21 & 2.34 &  2.31$\pm$1.74 &  4.40$\pm$3.33 & 1.91 & 9.88$\pm$7.53 &  16.55$\pm$9.56 & 1.68 \\
  & \texttt{chain\_1\_100} &  0.88$\pm$0.77 &  1.63$\pm$1.45 & 1.84 &  1.48$\pm$0.89 &  2.25$\pm$1.50 & 1.53 &  8.94$\pm$6.70 &   7.94$\pm$4.33 & 0.89 \\
\midrule
\multirow{3}{*}{DAGMA}
  & \texttt{chain\_1\_50}  &  5.62$\pm$4.51 &  10.17$\pm$9.29 & 1.81 &  12.31$\pm$11.56 & 21.44$\pm$20.64 & 1.74 & 40.65$\pm$27.88 &  70.18$\pm$48.35 & 1.73 \\
  & \texttt{chain\_1\_75}  &  4.78$\pm$3.70 &  7.73$\pm$7.29 & 1.62 &  9.61$\pm$8.44 & 14.87$\pm$13.37 & 1.55 & 32.44$\pm$19.88 &  51.82$\pm$32.07 & 1.60 \\
  & \texttt{chain\_1\_100} &  3.71$\pm$2.72 &  4.70$\pm$3.94 & 1.27 &  8.03$\pm$6.84 &  8.57$\pm$6.75 & 1.07 & 27.55$\pm$16.57 &  31.98$\pm$20.05 & 1.16 \\
\midrule
\multirow{3}{*}{NOTEARS-MLP}
  & \texttt{chain\_1\_50}  & 17.22$\pm$6.88 & 20.80$\pm$9.39 & 1.21 & 30.97$\pm$13.77 & 34.03$\pm$15.92 & 1.10 & 89.61$\pm$52.91 & 94.33$\pm$54.75 & 1.05 \\
  & \texttt{chain\_1\_75}  & 14.88$\pm$5.42 & 17.19$\pm$8.13 & 1.16 & 27.29$\pm$13.46 & 27.08$\pm$13.96 & 0.99 & 94.75$\pm$92.74 & 78.69$\pm$51.90 & 0.83 \\
  & \texttt{chain\_1\_100} & 12.27$\pm$3.93 & 10.50$\pm$4.91 & 0.86 & 24.28$\pm$10.36 & 15.31$\pm$6.86 & 0.63 & 78.30$\pm$59.71 & 41.49$\pm$24.72 & 0.53 \\
\bottomrule
\end{tabular}%
}
\end{table}

\begin{table}[h]
\centering
\caption{Single-chain runtime (seconds) at edge density $s{=}4$. Same conventions as Table~\ref{tab:single-chain-runtime-d2}.}
\label{tab:single-chain-runtime-d4}
\scriptsize
\setlength{\tabcolsep}{2.5pt}
\resizebox{\textwidth}{!}{%
\begin{tabular}{ll ccc ccc ccc}
\toprule
& & \multicolumn{3}{c}{$d=20$} & \multicolumn{3}{c}{$d=30$} & \multicolumn{3}{c}{$d=50$} \\
\cmidrule(lr){3-5}\cmidrule(lr){6-8}\cmidrule(lr){9-11}
Backbone & Chain length & PPO & PACO & Ratio & PPO & PACO & Ratio & PPO & PACO & Ratio \\
\midrule
\multirow{3}{*}{Linear NOTEARS}
  & \texttt{chain\_1\_50}  &  3.01$\pm$2.00 & 9.73$\pm$8.23 & 3.23 &  8.74$\pm$7.45 & 24.90$\pm$24.29 & 2.85 & 40.72$\pm$34.12 & 102.02$\pm$77.72 & 2.51 \\
  & \texttt{chain\_1\_75}  &  2.65$\pm$2.44 & 7.26$\pm$6.57 & 2.74 &  6.70$\pm$5.71 & 16.61$\pm$15.12 & 2.48 & 33.02$\pm$28.31 & 65.92$\pm$50.12 & 2.00 \\
  & \texttt{chain\_1\_100} &  1.91$\pm$1.22 &  4.74$\pm$3.02 & 2.49 &  5.42$\pm$4.99 & 11.14$\pm$8.64 & 2.06 & 25.30$\pm$16.61 &  41.04$\pm$25.98 & 1.62 \\
\midrule
\multirow{3}{*}{DAGMA}
  & \texttt{chain\_1\_50}  &  10.92$\pm$7.72 & 22.97$\pm$17.84 & 2.10 & 26.73$\pm$17.11 & 63.79$\pm$44.97 & 2.39 & 105.51$\pm$69.83 & 252.63$\pm$187.06 & 2.39 \\
  & \texttt{chain\_1\_75}  &  8.51$\pm$5.48 & 18.67$\pm$16.42 & 2.19 & 21.69$\pm$12.19 & 48.52$\pm$29.62 & 2.24 & 89.71$\pm$61.76 & 208.50$\pm$148.44 & 2.32 \\
  & \texttt{chain\_1\_100} &  6.93$\pm$4.62 & 12.84$\pm$8.83 & 1.85 & 18.44$\pm$11.25 & 34.33$\pm$18.71 & 1.86 & 69.95$\pm$40.67 & 155.49$\pm$112.75 & 2.22 \\
\midrule
\multirow{3}{*}{NOTEARS-MLP}
  & \texttt{chain\_1\_50}  & 19.63$\pm$6.49 & 25.06$\pm$9.72 & 1.28 & 32.70$\pm$12.02 & 36.87$\pm$14.58 & 1.13 & 93.03$\pm$35.74 & 104.93$\pm$47.29 & 1.13 \\
  & \texttt{chain\_1\_75}  & 18.21$\pm$5.81 & 23.48$\pm$8.90 & 1.29 & 30.08$\pm$10.51 & 31.68$\pm$12.71 & 1.05 & 77.20$\pm$25.62 & 88.24$\pm$39.65 & 1.14 \\
  & \texttt{chain\_1\_100} & 14.53$\pm$3.40 & 13.99$\pm$5.07 & 0.96 & 23.86$\pm$8.69 & 16.57$\pm$6.56 & 0.69 & 63.73$\pm$25.24 & 39.86$\pm$19.17 & 0.63 \\
\bottomrule
\end{tabular}%
}
\end{table}

\paragraph{Backbone-dependent overhead.}
For Linear NOTEARS and DAGMA, each gradient step involves matrix-function evaluations, and PACO can incur a constant-factor overhead, with observed PACO/PPO runtime ratios in $0.89$--$3.23$ across the grid. The overhead generally shrinks as the prior chain grows (\texttt{chain\_1\_100} cells), as a longer prior can more strongly restrict the search. The maximum observed ratio at $d{=}50$ is $2.51\times$ (Linear NOTEARS, $s{=}4$, \texttt{chain\_1\_50}); at $s{=}2$ it does not exceed $1.83\times$.

\paragraph{NOTEARS-MLP: overhead absorbed by neural inner loop.}
For NOTEARS-MLP the per-step cost includes per-variable MLP backward passes as well as matrix-exponential evaluation. The Frechet overhead is small in relative terms (observed runtime ratio $\leq 1.28$ at \texttt{chain\_1\_50}), and at the longest single-chain prior (\texttt{chain\_1\_100}) PACO is uniformly faster than PPO across both densities and all $d$ after aggregation over graph models, with the largest speedup ($1/0.53\approx1.89\times$) at $s{=}2$, $d{=}50$. In this regime the chain prior constrains a long sequence of variable orders.

\paragraph{Summary.}
The empirical results confirm Section~\ref{sec:methodology}'s prediction: PACO's runtime advantage is concentrated in regimes where the prior induces multiple paths, and in single-chain regimes there can be a backbone-dependent constant-factor overhead. The observed overhead is at most $2.51\times$ at $d{=}50$ for linear backbones and substantially smaller for NOTEARS-MLP, where PACO is often faster. At high path counts, Section~\ref{sec:experiments} reports approximately $8$--$38\times$ speedups.

\section{Complete Synthetic Results}
\label{app:complete-results}

This appendix reports the complete synthetic benchmark for the PACO, PPO, and unconstrained baselines. Table~\ref{tab:appendix-full-synthetic} aggregates structural recovery (SHD, TPR, FDR, F1) and prior-order obedience across all single-chain length fractions (\texttt{chain\_1\_50/75/100}) and all multi-chain counts (\texttt{chain\_2\_50}, \texttt{chain\_3\_50}, \texttt{chain\_5\_50}, \texttt{chain\_10\_50}) for each backbone. The figures that follow break down the same data by noise model and edge density; each figure fixes one method family, one partial-order regime, and one graph family.

\paragraph{Hardware and runtime environment.}
For the $K=10$ synthetic benchmark, linear NOTEARS and DAGMA experiments use four CPU cores and 8\,GB memory; NOTEARS-MLP experiments use four CPU cores, 16\,GB memory, and one NVIDIA L40S GPU. Paired PPO and PACO runs execute sequentially on the same node, with their order alternated across dataset seeds. Computation uses double precision, with BLAS/OpenMP thread counts set to one. CPU matrix functions use NumPy/SciPy, while MLP matrix exponentials use PyTorch on GPU. The main-grid MLP runs use PyTorch 2.11.0 with CUDA 13.0. The additional runs use Python 3.11, NumPy 2.3.5, and SciPy 1.17.1. For the $d=100$ experiments, PPO runs have time limits of up to 34 hours; timed-out runs contribute their respective limits as lower bounds on runtime.

\begin{table}[t]
\centering
\caption{Complete synthetic benchmark across all single-chain length fractions and multi-chain counts. Cells report mean$\pm$std across completed matched pairs in the cell. Each backbone block lists the unconstrained baseline (top row, no prior) and matched PPO/PACO pairs; bold marks the strictly better mean within a pair at the displayed precision (ties unbolded; baselines excluded from comparison). Baseline Obed shown as ``---'' (no prior to violate). Aggregated over $K=10$ seeds across noise (\texttt{gauss},\texttt{exp}) and graph (\texttt{ER},\texttt{SF}) configurations (linear/DAGMA: $80$ pairs per cell; NOTEARS-MLP: normally $40$, with $39$ and $38$ for 3 and 5 chains at $d=50$, single \texttt{mim} noise model).}
\label{tab:appendix-full-synthetic}
\scriptsize
\setlength{\tabcolsep}{1.5pt}
\renewcommand{\arraystretch}{0.9}
\resizebox{\textwidth}{!}{%
\begin{tabular}{l ccccc ccccc ccccc}
  \toprule
  \multirow{2}{*}{Method-Prior} & \multicolumn{5}{c}{$d=20$} & \multicolumn{5}{c}{$d=30$} & \multicolumn{5}{c}{$d=50$} \\
  \cmidrule(lr){2-6} \cmidrule(lr){7-11} \cmidrule(lr){12-16}
  & SHD$\downarrow$ & TPR$\uparrow$ & FDR$\downarrow$ & F1$\uparrow$ & Obed$\uparrow$ & SHD$\downarrow$ & TPR$\uparrow$ & FDR$\downarrow$ & F1$\uparrow$ & Obed$\uparrow$ & SHD$\downarrow$ & TPR$\uparrow$ & FDR$\downarrow$ & F1$\uparrow$ & Obed$\uparrow$ \\
      \midrule
      \multicolumn{16}{l}{\textbf{Linear NOTEARS}} \\
      \midrule
      NOTEARS (no prior) & 26.20$\pm$18.01 & 0.66$\pm$0.15 & 0.13$\pm$0.11 & 0.75$\pm$0.13 & --- & 34.39$\pm$24.16 & 0.72$\pm$0.12 & 0.11$\pm$0.10 & 0.79$\pm$0.11 & --- & 52.46$\pm$38.05 & 0.75$\pm$0.10 & 0.10$\pm$0.09 & 0.82$\pm$0.09 & --- \\
      \cmidrule(lr){1-16}
      PPO-1-chain-50 & 23.35$\pm$16.39 & 0.70$\pm$0.13 & 0.11$\pm$0.10 & 0.78$\pm$0.11 & 1.00 & 30.82$\pm$22.49 & 0.75$\pm$0.11 & 0.09$\pm$0.08 & 0.82$\pm$0.10 & 1.00 & \textbf{44.46$\pm$31.21} & 0.78$\pm$0.09 & \textbf{0.07$\pm$0.07} & \textbf{0.85$\pm$0.08} & 1.00 \\
      PACO-1-chain-50 & \textbf{23.26$\pm$16.19} & 0.70$\pm$0.13 & 0.11$\pm$0.09 & 0.78$\pm$0.11 & 1.00 & \textbf{30.52$\pm$21.62} & 0.75$\pm$0.11 & 0.09$\pm$0.08 & 0.82$\pm$0.09 & 1.00 & 46.24$\pm$34.18 & 0.78$\pm$0.09 & 0.08$\pm$0.08 & 0.84$\pm$0.08 & 1.00 \\
      PPO-1-chain-75 & 21.82$\pm$14.58 & 0.72$\pm$0.12 & 0.09$\pm$0.08 & 0.80$\pm$0.10 & 1.00 & 28.31$\pm$19.34 & 0.76$\pm$0.10 & 0.08$\pm$0.06 & 0.83$\pm$0.08 & 1.00 & \textbf{39.36$\pm$25.17} & 0.80$\pm$0.07 & 0.06$\pm$0.05 & 0.86$\pm$0.06 & 0.975 \\
      PACO-1-chain-75 & \textbf{21.16$\pm$14.57} & 0.72$\pm$0.12 & 0.09$\pm$0.07 & 0.80$\pm$0.10 & 1.00 & \textbf{28.27$\pm$19.17} & 0.76$\pm$0.10 & 0.08$\pm$0.07 & 0.83$\pm$0.08 & 1.00 & 39.46$\pm$26.13 & 0.80$\pm$0.07 & \textbf{0.05$\pm$0.05} & 0.86$\pm$0.06 & \textbf{1.00} \\
      PPO-1-chain-100 & 18.60$\pm$11.97 & 0.75$\pm$0.10 & 0.06$\pm$0.05 & 0.83$\pm$0.08 & 1.00 & 24.45$\pm$15.86 & 0.79$\pm$0.09 & 0.05$\pm$0.04 & 0.86$\pm$0.06 & 1.00 & 34.90$\pm$20.80 & 0.82$\pm$0.06 & 0.04$\pm$0.03 & 0.88$\pm$0.04 & 0.963 \\
      PACO-1-chain-100 & \textbf{18.44$\pm$11.89} & 0.75$\pm$0.10 & 0.06$\pm$0.05 & 0.83$\pm$0.07 & 1.00 & \textbf{24.41$\pm$15.88} & 0.79$\pm$0.09 & 0.05$\pm$0.04 & 0.86$\pm$0.06 & 1.00 & \textbf{34.61$\pm$20.66} & 0.82$\pm$0.06 & 0.04$\pm$0.03 & 0.88$\pm$0.04 & \textbf{1.00} \\
      PPO-2-chain-50 & \textbf{21.54$\pm$13.98} & 0.72$\pm$0.11 & 0.10$\pm$0.08 & 0.80$\pm$0.10 & 1.00 & 28.98$\pm$20.22 & 0.76$\pm$0.10 & 0.08$\pm$0.07 & 0.83$\pm$0.08 & 1.00 & 41.52$\pm$27.87 & 0.79$\pm$0.08 & 0.06$\pm$0.05 & 0.86$\pm$0.06 & 1.00 \\
      PACO-2-chain-50 & 21.71$\pm$14.58 & 0.72$\pm$0.12 & 0.10$\pm$0.08 & 0.80$\pm$0.10 & 1.00 & \textbf{28.12$\pm$19.05} & 0.76$\pm$0.10 & \textbf{0.07$\pm$0.07} & 0.83$\pm$0.08 & 1.00 & \textbf{40.67$\pm$26.83} & 0.79$\pm$0.08 & 0.06$\pm$0.05 & 0.86$\pm$0.06 & 1.00 \\
      PPO-3-chain-50 & 21.30$\pm$14.27 & 0.72$\pm$0.12 & 0.09$\pm$0.08 & 0.80$\pm$0.10 & 1.00 & 27.44$\pm$18.34 & 0.77$\pm$0.10 & 0.07$\pm$0.06 & 0.84$\pm$0.08 & 1.00 & 39.56$\pm$25.04 & 0.80$\pm$0.07 & 0.06$\pm$0.05 & 0.86$\pm$0.06 & 1.00 \\
      PACO-3-chain-50 & \textbf{20.39$\pm$13.04} & \textbf{0.73$\pm$0.11} & \textbf{0.08$\pm$0.07} & \textbf{0.81$\pm$0.09} & 1.00 & \textbf{26.36$\pm$17.14} & 0.77$\pm$0.09 & \textbf{0.06$\pm$0.05} & \textbf{0.85$\pm$0.07} & 1.00 & \textbf{38.65$\pm$26.09} & 0.80$\pm$0.07 & \textbf{0.05$\pm$0.05} & \textbf{0.87$\pm$0.06} & 1.00 \\
      PPO-5-chain-50 & 19.57$\pm$12.84 & 0.74$\pm$0.11 & 0.07$\pm$0.06 & 0.82$\pm$0.08 & 1.00 & 25.30$\pm$16.66 & 0.78$\pm$0.09 & 0.06$\pm$0.04 & 0.85$\pm$0.07 & 1.00 & 38.00$\pm$23.71 & 0.81$\pm$0.07 & 0.05$\pm$0.04 & 0.87$\pm$0.05 & 0.988 \\
      PACO-5-chain-50 & \textbf{19.14$\pm$12.16} & \textbf{0.75$\pm$0.10} & 0.07$\pm$0.05 & \textbf{0.83$\pm$0.08} & 1.00 & \textbf{25.12$\pm$16.55} & 0.78$\pm$0.09 & \textbf{0.05$\pm$0.04} & \textbf{0.86$\pm$0.07} & 1.00 & \textbf{36.90$\pm$22.64} & 0.81$\pm$0.06 & 0.05$\pm$0.04 & 0.87$\pm$0.05 & \textbf{1.00} \\
      PPO-10-chain-50 & 18.93$\pm$11.95 & 0.75$\pm$0.10 & 0.07$\pm$0.06 & 0.83$\pm$0.08 & 1.00 & 24.91$\pm$16.33 & 0.78$\pm$0.09 & 0.05$\pm$0.04 & 0.86$\pm$0.06 & 1.00 & 35.15$\pm$21.10 & 0.82$\pm$0.06 & 0.04$\pm$0.03 & 0.88$\pm$0.04 & 0.963 \\
      PACO-10-chain-50 & \textbf{18.70$\pm$11.81} & 0.75$\pm$0.10 & 0.07$\pm$0.05 & 0.83$\pm$0.07 & 1.00 & \textbf{24.65$\pm$15.96} & \textbf{0.79$\pm$0.09} & 0.05$\pm$0.04 & 0.86$\pm$0.06 & 1.00 & \textbf{34.75$\pm$20.78} & 0.82$\pm$0.06 & 0.04$\pm$0.03 & 0.88$\pm$0.04 & \textbf{1.00} \\
      \midrule
      \multicolumn{16}{l}{\textbf{DAGMA}} \\
      \midrule
      DAGMA (no prior) & 24.96$\pm$16.30 & 0.67$\pm$0.14 & 0.12$\pm$0.10 & 0.76$\pm$0.12 & --- & 31.56$\pm$21.68 & 0.73$\pm$0.11 & 0.09$\pm$0.07 & 0.81$\pm$0.09 & --- & 49.66$\pm$35.68 & 0.75$\pm$0.11 & 0.07$\pm$0.07 & 0.83$\pm$0.09 & --- \\
      \cmidrule(lr){1-16}
      PPO-1-chain-50 & 22.94$\pm$15.48 & \textbf{0.70$\pm$0.12} & 0.10$\pm$0.08 & 0.78$\pm$0.10 & 1.00 & 32.06$\pm$22.86 & 0.74$\pm$0.12 & 0.09$\pm$0.08 & 0.81$\pm$0.10 & 1.00 & 54.08$\pm$39.26 & 0.74$\pm$0.11 & 0.09$\pm$0.08 & 0.82$\pm$0.10 & 1.00 \\
      PACO-1-chain-50 & \textbf{22.84$\pm$14.89} & 0.69$\pm$0.12 & \textbf{0.09$\pm$0.07} & 0.78$\pm$0.10 & 1.00 & \textbf{30.20$\pm$21.40} & 0.74$\pm$0.11 & \textbf{0.08$\pm$0.07} & \textbf{0.82$\pm$0.09} & 1.00 & \textbf{48.67$\pm$33.97} & \textbf{0.75$\pm$0.10} & \textbf{0.07$\pm$0.06} & \textbf{0.83$\pm$0.08} & 1.00 \\
      PPO-1-chain-75 & 22.15$\pm$15.07 & 0.71$\pm$0.12 & 0.09$\pm$0.08 & 0.80$\pm$0.10 & 1.00 & 31.73$\pm$20.31 & 0.74$\pm$0.10 & 0.09$\pm$0.07 & 0.81$\pm$0.08 & 1.00 & 48.55$\pm$31.89 & 0.76$\pm$0.09 & 0.07$\pm$0.06 & 0.83$\pm$0.07 & 1.00 \\
      PACO-1-chain-75 & \textbf{20.82$\pm$13.27} & \textbf{0.72$\pm$0.11} & \textbf{0.08$\pm$0.06} & \textbf{0.81$\pm$0.09} & 1.00 & \textbf{28.07$\pm$18.82} & \textbf{0.76$\pm$0.10} & \textbf{0.07$\pm$0.05} & \textbf{0.83$\pm$0.08} & 1.00 & \textbf{42.15$\pm$27.71} & \textbf{0.78$\pm$0.08} & \textbf{0.05$\pm$0.05} & \textbf{0.85$\pm$0.07} & 1.00 \\
      PPO-1-chain-100 & 21.20$\pm$14.61 & 0.73$\pm$0.11 & 0.09$\pm$0.07 & 0.81$\pm$0.09 & 1.00 & 30.26$\pm$20.38 & 0.75$\pm$0.11 & 0.08$\pm$0.06 & 0.82$\pm$0.08 & 1.00 & 42.84$\pm$26.80 & 0.78$\pm$0.08 & 0.06$\pm$0.04 & 0.85$\pm$0.06 & 1.00 \\
      PACO-1-chain-100 & \textbf{19.16$\pm$12.41} & \textbf{0.75$\pm$0.10} & \textbf{0.07$\pm$0.05} & \textbf{0.83$\pm$0.08} & 1.00 & \textbf{25.43$\pm$16.33} & \textbf{0.78$\pm$0.09} & \textbf{0.05$\pm$0.04} & \textbf{0.85$\pm$0.06} & 1.00 & \textbf{37.16$\pm$22.66} & \textbf{0.80$\pm$0.07} & \textbf{0.04$\pm$0.03} & \textbf{0.87$\pm$0.05} & 1.00 \\
      PPO-2-chain-50 & 21.61$\pm$14.39 & 0.72$\pm$0.12 & 0.09$\pm$0.07 & 0.80$\pm$0.10 & 1.00 & 29.89$\pm$19.24 & 0.74$\pm$0.10 & 0.07$\pm$0.06 & 0.82$\pm$0.08 & 1.00 & 45.71$\pm$29.81 & 0.77$\pm$0.08 & 0.06$\pm$0.05 & 0.84$\pm$0.07 & 1.00 \\
      PACO-2-chain-50 & \textbf{20.81$\pm$13.09} & 0.72$\pm$0.11 & \textbf{0.08$\pm$0.06} & \textbf{0.81$\pm$0.08} & 1.00 & \textbf{27.93$\pm$18.30} & \textbf{0.76$\pm$0.10} & 0.07$\pm$0.06 & \textbf{0.84$\pm$0.07} & 1.00 & \textbf{43.54$\pm$29.71} & \textbf{0.78$\pm$0.08} & 0.06$\pm$0.06 & \textbf{0.85$\pm$0.07} & 1.00 \\
      PPO-3-chain-50 & 21.48$\pm$14.73 & 0.72$\pm$0.12 & 0.09$\pm$0.07 & 0.80$\pm$0.10 & 1.00 & 28.89$\pm$18.92 & 0.75$\pm$0.10 & 0.07$\pm$0.05 & 0.83$\pm$0.08 & 1.00 & 51.00$\pm$62.97 & 0.78$\pm$0.09 & 0.08$\pm$0.11 & 0.84$\pm$0.10 & 0.988 \\
      PACO-3-chain-50 & \textbf{20.35$\pm$13.08} & \textbf{0.73$\pm$0.11} & \textbf{0.07$\pm$0.06} & \textbf{0.81$\pm$0.08} & 1.00 & \textbf{27.12$\pm$17.31} & \textbf{0.76$\pm$0.09} & \textbf{0.06$\pm$0.05} & \textbf{0.84$\pm$0.07} & 1.00 & \textbf{41.49$\pm$27.04} & \textbf{0.79$\pm$0.08} & \textbf{0.05$\pm$0.04} & \textbf{0.86$\pm$0.06} & \textbf{1.00} \\
      PPO-5-chain-50 & 20.11$\pm$13.04 & 0.74$\pm$0.11 & 0.07$\pm$0.06 & 0.82$\pm$0.09 & 1.00 & 27.52$\pm$18.19 & 0.76$\pm$0.10 & 0.06$\pm$0.05 & 0.84$\pm$0.07 & 1.00 & 46.12$\pm$34.32 & 0.77$\pm$0.11 & 0.08$\pm$0.11 & 0.84$\pm$0.11 & 1.00 \\
      PACO-5-chain-50 & \textbf{19.45$\pm$12.44} & 0.74$\pm$0.10 & 0.07$\pm$0.05 & 0.82$\pm$0.08 & 1.00 & \textbf{26.02$\pm$17.23} & \textbf{0.77$\pm$0.09} & \textbf{0.05$\pm$0.04} & \textbf{0.85$\pm$0.07} & 1.00 & \textbf{39.36$\pm$25.35} & \textbf{0.80$\pm$0.07} & \textbf{0.05$\pm$0.04} & \textbf{0.87$\pm$0.06} & 1.00 \\
      PPO-10-chain-50 & 20.93$\pm$14.03 & 0.73$\pm$0.11 & 0.08$\pm$0.07 & 0.81$\pm$0.09 & 1.00 & 28.57$\pm$18.53 & 0.76$\pm$0.10 & 0.07$\pm$0.05 & 0.83$\pm$0.07 & 1.00 & 41.94$\pm$26.88 & 0.78$\pm$0.08 & 0.05$\pm$0.04 & 0.86$\pm$0.06 & 1.00 \\
      PACO-10-chain-50 & \textbf{18.96$\pm$12.29} & \textbf{0.75$\pm$0.10} & \textbf{0.06$\pm$0.05} & \textbf{0.83$\pm$0.08} & 1.00 & \textbf{25.41$\pm$16.48} & \textbf{0.78$\pm$0.09} & \textbf{0.05$\pm$0.04} & \textbf{0.85$\pm$0.06} & 1.00 & \textbf{37.65$\pm$23.23} & \textbf{0.80$\pm$0.07} & \textbf{0.04$\pm$0.03} & \textbf{0.87$\pm$0.05} & 1.00 \\
      \midrule
      \multicolumn{16}{l}{\textbf{NOTEARS-MLP}} \\
      \midrule
      NOTEARS-MLP (no prior) & 17.90$\pm$7.12 & 0.81$\pm$0.08 & 0.14$\pm$0.07 & 0.83$\pm$0.04 & --- & 25.00$\pm$14.76 & 0.77$\pm$0.14 & 0.07$\pm$0.05 & 0.84$\pm$0.08 & --- & 43.30$\pm$31.05 & 0.73$\pm$0.17 & 0.03$\pm$0.02 & 0.83$\pm$0.11 & --- \\
      \cmidrule(lr){1-16}
      PPO-1-chain-50 & 17.75$\pm$6.83 & 0.82$\pm$0.08 & 0.14$\pm$0.08 & 0.83$\pm$0.04 & 1.00 & 23.95$\pm$14.35 & 0.78$\pm$0.13 & 0.06$\pm$0.05 & 0.85$\pm$0.08 & 1.00 & 42.65$\pm$30.94 & 0.74$\pm$0.17 & 0.02$\pm$0.02 & 0.83$\pm$0.11 & 1.00 \\
      PACO-1-chain-50 & \textbf{17.48$\pm$6.32} & 0.82$\pm$0.07 & 0.14$\pm$0.09 & \textbf{0.84$\pm$0.04} & 1.00 & \textbf{23.93$\pm$13.92} & 0.78$\pm$0.13 & 0.06$\pm$0.05 & 0.85$\pm$0.08 & 1.00 & 42.65$\pm$30.99 & 0.74$\pm$0.17 & 0.02$\pm$0.02 & 0.83$\pm$0.11 & 1.00 \\
      PPO-1-chain-75 & \textbf{16.75$\pm$5.97} & 0.83$\pm$0.07 & 0.13$\pm$0.07 & 0.84$\pm$0.04 & 1.00 & \textbf{23.68$\pm$14.13} & 0.78$\pm$0.13 & 0.06$\pm$0.04 & 0.85$\pm$0.08 & 1.00 & 42.23$\pm$31.29 & 0.74$\pm$0.17 & 0.02$\pm$0.02 & 0.83$\pm$0.11 & 1.00 \\
      PACO-1-chain-75 & 16.77$\pm$6.43 & 0.83$\pm$0.07 & 0.13$\pm$0.08 & \textbf{0.85$\pm$0.04} & 1.00 & 23.82$\pm$13.64 & \textbf{0.79$\pm$0.13} & 0.06$\pm$0.05 & 0.85$\pm$0.07 & 1.00 & \textbf{42.08$\pm$31.32} & 0.74$\pm$0.17 & 0.02$\pm$0.02 & 0.83$\pm$0.11 & 1.00 \\
      PPO-1-chain-100 & \textbf{15.95$\pm$5.88} & 0.83$\pm$0.08 & \textbf{0.11$\pm$0.07} & 0.85$\pm$0.04 & 1.00 & \textbf{23.18$\pm$13.89} & 0.79$\pm$0.13 & \textbf{0.05$\pm$0.04} & 0.85$\pm$0.08 & 1.00 & 42.10$\pm$31.67 & 0.74$\pm$0.17 & 0.02$\pm$0.02 & 0.83$\pm$0.11 & 1.00 \\
      PACO-1-chain-100 & 16.23$\pm$6.01 & \textbf{0.84$\pm$0.07} & 0.12$\pm$0.08 & 0.85$\pm$0.04 & 1.00 & 23.27$\pm$12.92 & 0.79$\pm$0.13 & 0.06$\pm$0.05 & 0.85$\pm$0.07 & 1.00 & \textbf{41.40$\pm$31.12} & \textbf{0.75$\pm$0.17} & 0.02$\pm$0.02 & \textbf{0.84$\pm$0.11} & 1.00 \\
      PPO-2-chain-50 & \textbf{16.75$\pm$5.84} & 0.83$\pm$0.07 & \textbf{0.13$\pm$0.08} & 0.84$\pm$0.04 & 1.00 & 23.85$\pm$13.69 & 0.78$\pm$0.13 & 0.06$\pm$0.04 & 0.84$\pm$0.07 & 1.00 & 43.48$\pm$30.60 & 0.73$\pm$0.17 & 0.03$\pm$0.03 & 0.82$\pm$0.11 & 0.975 \\
      PACO-2-chain-50 & 16.85$\pm$5.61 & \textbf{0.84$\pm$0.07} & 0.14$\pm$0.08 & 0.84$\pm$0.03 & 1.00 & \textbf{23.77$\pm$13.17} & \textbf{0.79$\pm$0.13} & 0.06$\pm$0.05 & \textbf{0.85$\pm$0.07} & 1.00 & \textbf{42.05$\pm$31.24} & \textbf{0.74$\pm$0.17} & \textbf{0.02$\pm$0.02} & \textbf{0.83$\pm$0.11} & \textbf{1.00} \\
      PPO-3-chain-50 & \textbf{16.50$\pm$6.12} & 0.83$\pm$0.07 & \textbf{0.12$\pm$0.09} & 0.85$\pm$0.04 & 1.00 & 23.48$\pm$13.67 & 0.78$\pm$0.14 & 0.06$\pm$0.04 & 0.85$\pm$0.08 & 0.975 & 43.46$\pm$29.69 & 0.73$\pm$0.17 & 0.04$\pm$0.04 & 0.82$\pm$0.11 & 0.923 \\
      PACO-3-chain-50 & 16.93$\pm$6.12 & \textbf{0.84$\pm$0.07} & 0.14$\pm$0.08 & 0.85$\pm$0.04 & 1.00 & \textbf{23.30$\pm$13.49} & \textbf{0.79$\pm$0.13} & 0.06$\pm$0.04 & 0.85$\pm$0.07 & \textbf{1.00} & \textbf{40.67$\pm$29.97} & \textbf{0.75$\pm$0.17} & \textbf{0.02$\pm$0.02} & \textbf{0.84$\pm$0.11} & \textbf{1.00} \\
      PPO-5-chain-50 & \textbf{16.15$\pm$6.19} & \textbf{0.84$\pm$0.07} & \textbf{0.12$\pm$0.08} & 0.85$\pm$0.04 & 1.00 & 23.02$\pm$13.13 & 0.79$\pm$0.13 & \textbf{0.05$\pm$0.05} & 0.85$\pm$0.07 & 1.00 & 42.32$\pm$30.08 & 0.74$\pm$0.17 & 0.03$\pm$0.02 & 0.83$\pm$0.11 & 0.816 \\
      PACO-5-chain-50 & 16.70$\pm$6.35 & 0.83$\pm$0.07 & 0.13$\pm$0.08 & 0.85$\pm$0.04 & 1.00 & 23.02$\pm$13.05 & 0.79$\pm$0.13 & 0.06$\pm$0.05 & 0.85$\pm$0.07 & 1.00 & \textbf{40.63$\pm$29.59} & \textbf{0.75$\pm$0.17} & \textbf{0.02$\pm$0.02} & \textbf{0.84$\pm$0.11} & \textbf{1.00} \\
      PPO-10-chain-50 & 16.15$\pm$5.62 & 0.83$\pm$0.08 & 0.12$\pm$0.08 & 0.85$\pm$0.04 & 1.00 & \textbf{23.10$\pm$14.09} & 0.79$\pm$0.13 & \textbf{0.05$\pm$0.04} & 0.85$\pm$0.08 & 1.00 & 42.12$\pm$31.45 & 0.74$\pm$0.17 & 0.02$\pm$0.02 & 0.83$\pm$0.11 & 1.00 \\
      PACO-10-chain-50 & 16.15$\pm$5.90 & \textbf{0.84$\pm$0.07} & 0.12$\pm$0.07 & 0.85$\pm$0.03 & 1.00 & 23.30$\pm$12.91 & 0.79$\pm$0.13 & 0.06$\pm$0.05 & 0.85$\pm$0.07 & 1.00 & \textbf{41.27$\pm$31.25} & \textbf{0.75$\pm$0.17} & 0.02$\pm$0.02 & \textbf{0.84$\pm$0.11} & 1.00 \\
  \bottomrule
\end{tabular}%
}
\end{table}

\subsection{Linear NOTEARS Results}

\begin{figure}[H]
    \centering
    \includegraphics[width=0.8\textwidth]{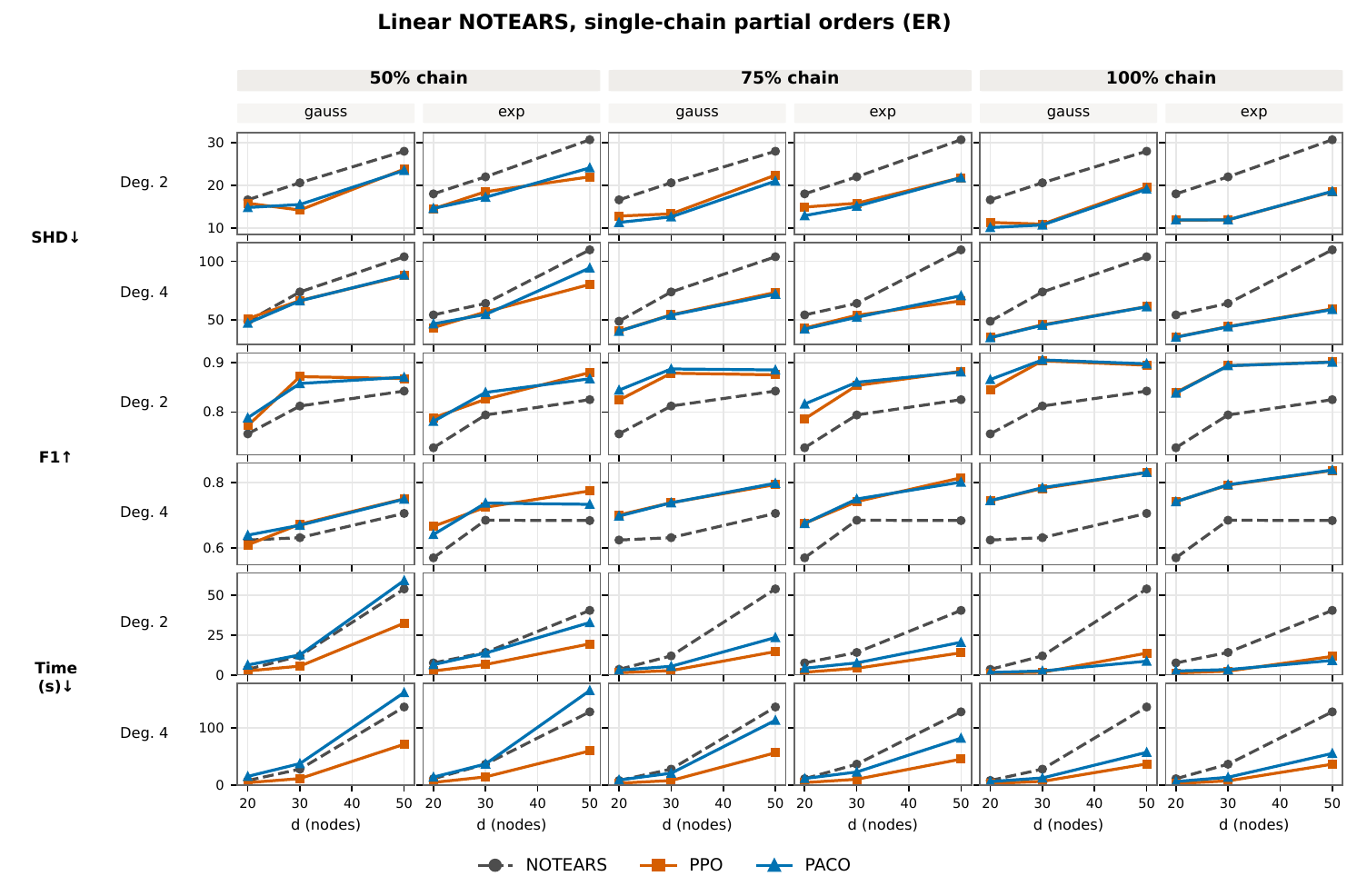}
    \caption{Linear NOTEARS on ER graphs, single-chain priors. Each panel: metric vs.\ $d\in\{20,30,50\}$ for unconstrained NOTEARS (gray dashed), PPO (orange), PACO (blue); points are means over $K{=}10$ seeds. SHD and F1 differences between PPO and PACO vary across settings; PACO generally incurs a constant-factor Frechet overhead in wall-clock time.}
    \label{fig:app-linear-single-er}
\end{figure}

\begin{figure}[H]
    \centering
    \includegraphics[width=0.8\textwidth]{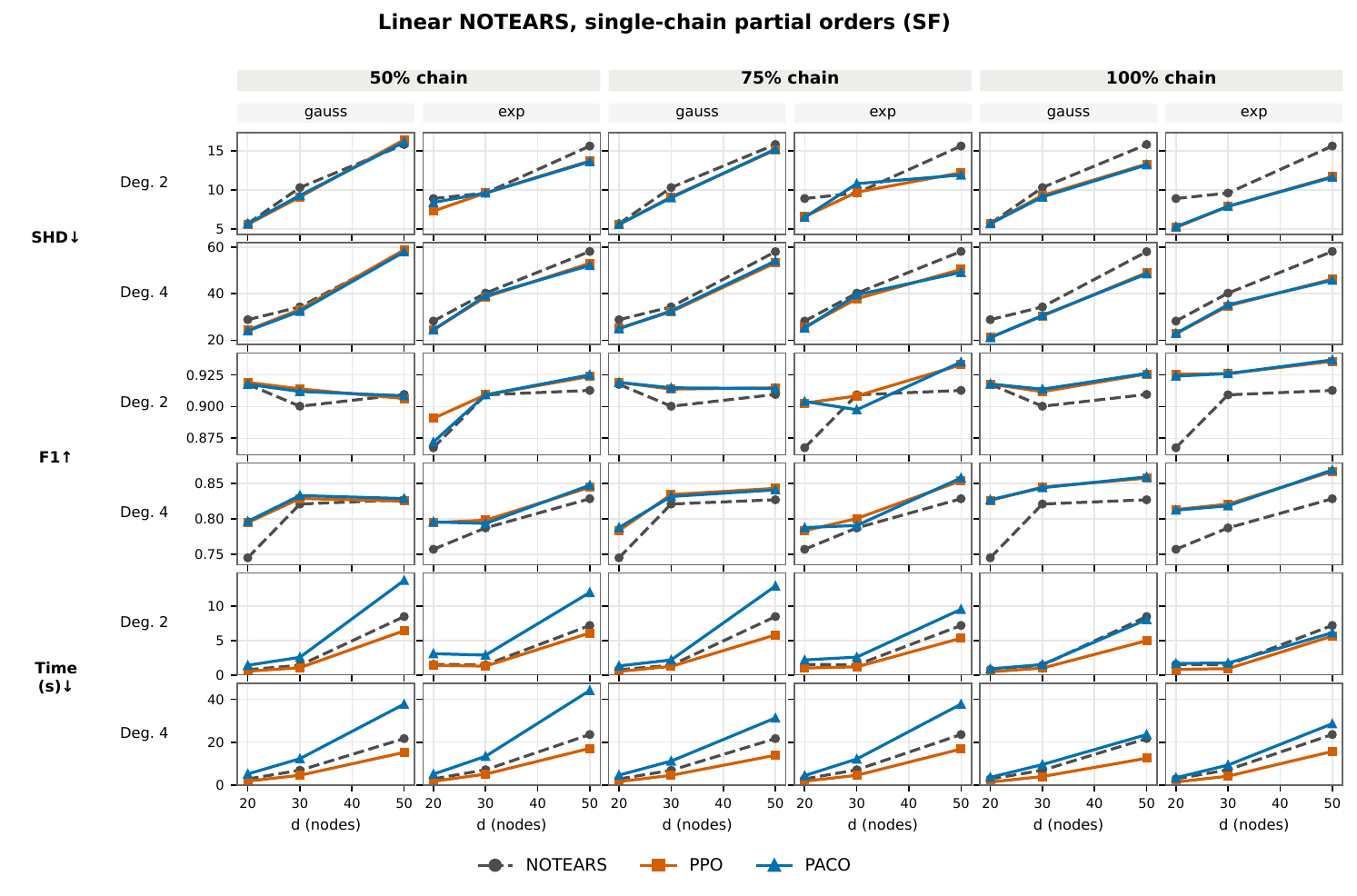}
    \caption{Linear NOTEARS on SF graphs, single-chain priors. Each panel: metric vs.\ $d\in\{20,30,50\}$ for unconstrained NOTEARS (gray dashed), PPO (orange), PACO (blue); points are means over $K{=}10$ seeds. As on ER, PPO and PACO have similar structural-recovery trends; prior-induced gains over the unconstrained baseline vary with chain length.}
    \label{fig:app-linear-single-sf}
\end{figure}

\begin{figure}[H]
    \centering
    \includegraphics[width=\textwidth]{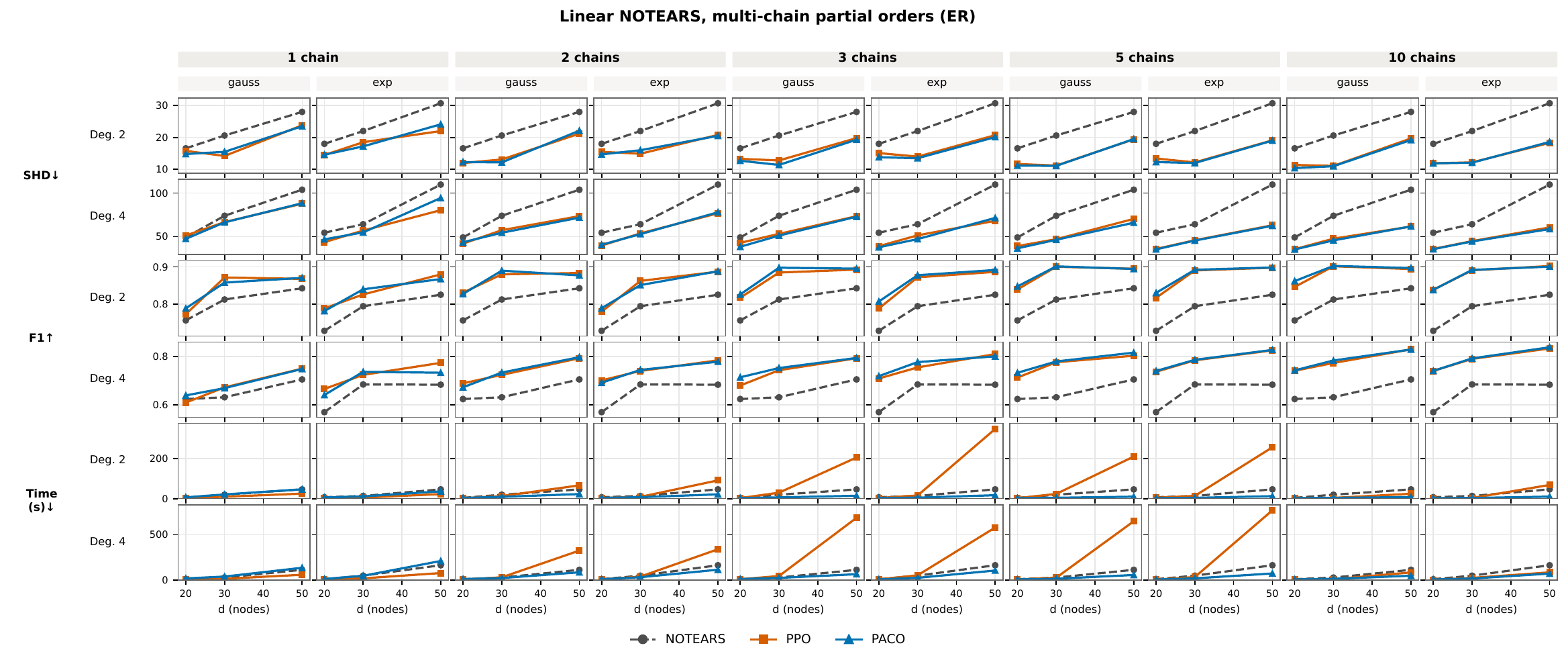}
    \caption{Linear NOTEARS on ER graphs, multi-chain priors $c\in\{1,2,3,5,10\}$ at chain length $0.5d$. Each panel: metric vs.\ $d\in\{20,30,50\}$ for unconstrained NOTEARS (gray dashed), PPO (orange), PACO (blue); points are means over $K{=}10$ seeds. SHD and F1 differences between PPO and PACO vary across settings; PACO can be faster in multi-chain settings, reflecting the path-count-dependent cost of path decomposition.}
    \label{fig:app-linear-multi-er}
\end{figure}

\begin{figure}[H]
    \centering
    \includegraphics[width=\textwidth]{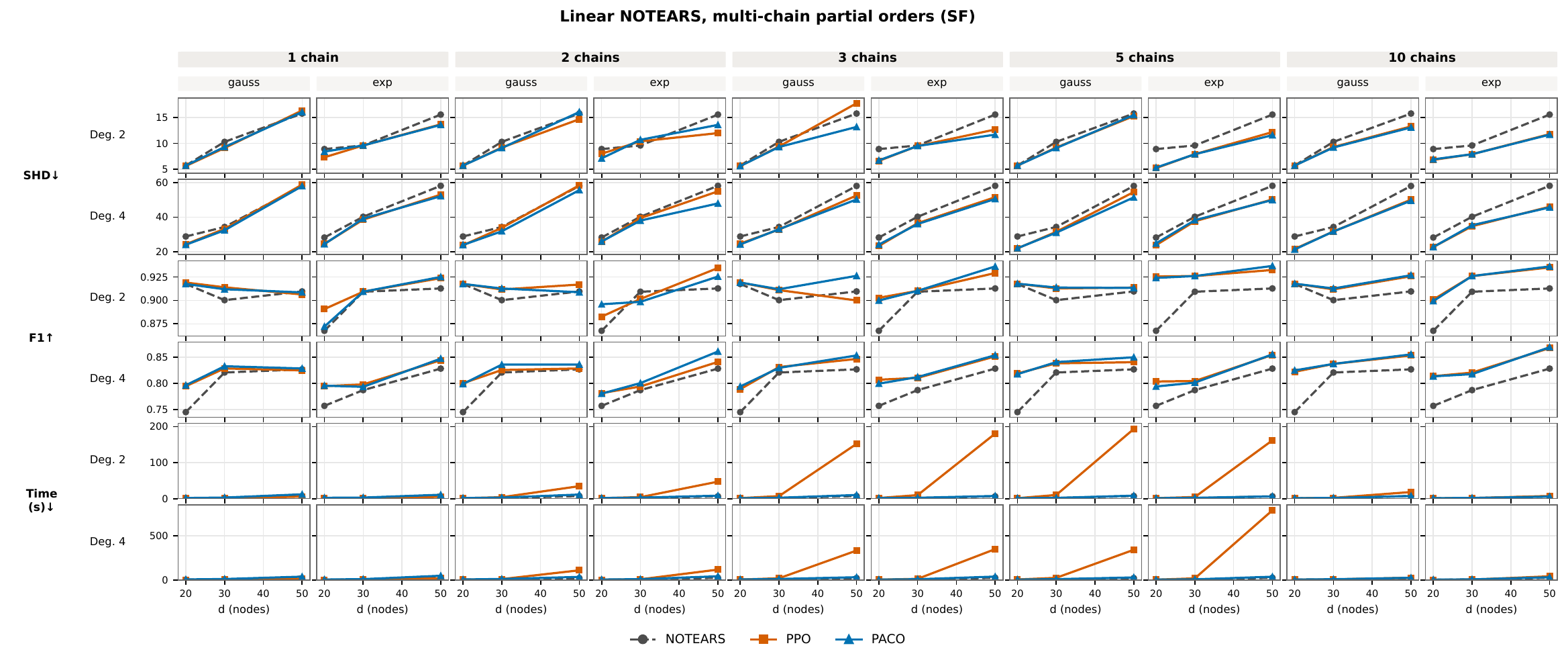}
    \caption{Linear NOTEARS on SF graphs, multi-chain priors $c\in\{1,2,3,5,10\}$ at chain length $0.5d$. Each panel: metric vs.\ $d\in\{20,30,50\}$ for unconstrained NOTEARS (gray dashed), PPO (orange), PACO (blue); points are means over $K{=}10$ seeds. Recovery differences and PACO runtime gains vary across settings, as on ER; the runtime gap depends on the induced $|\mathcal{P}(O^-)|$ for fixed $c$.}
    \label{fig:app-linear-multi-sf}
\end{figure}

\clearpage
\subsection{DAGMA Results}

\begin{figure}[H]
    \centering
    \includegraphics[width=0.8\textwidth]{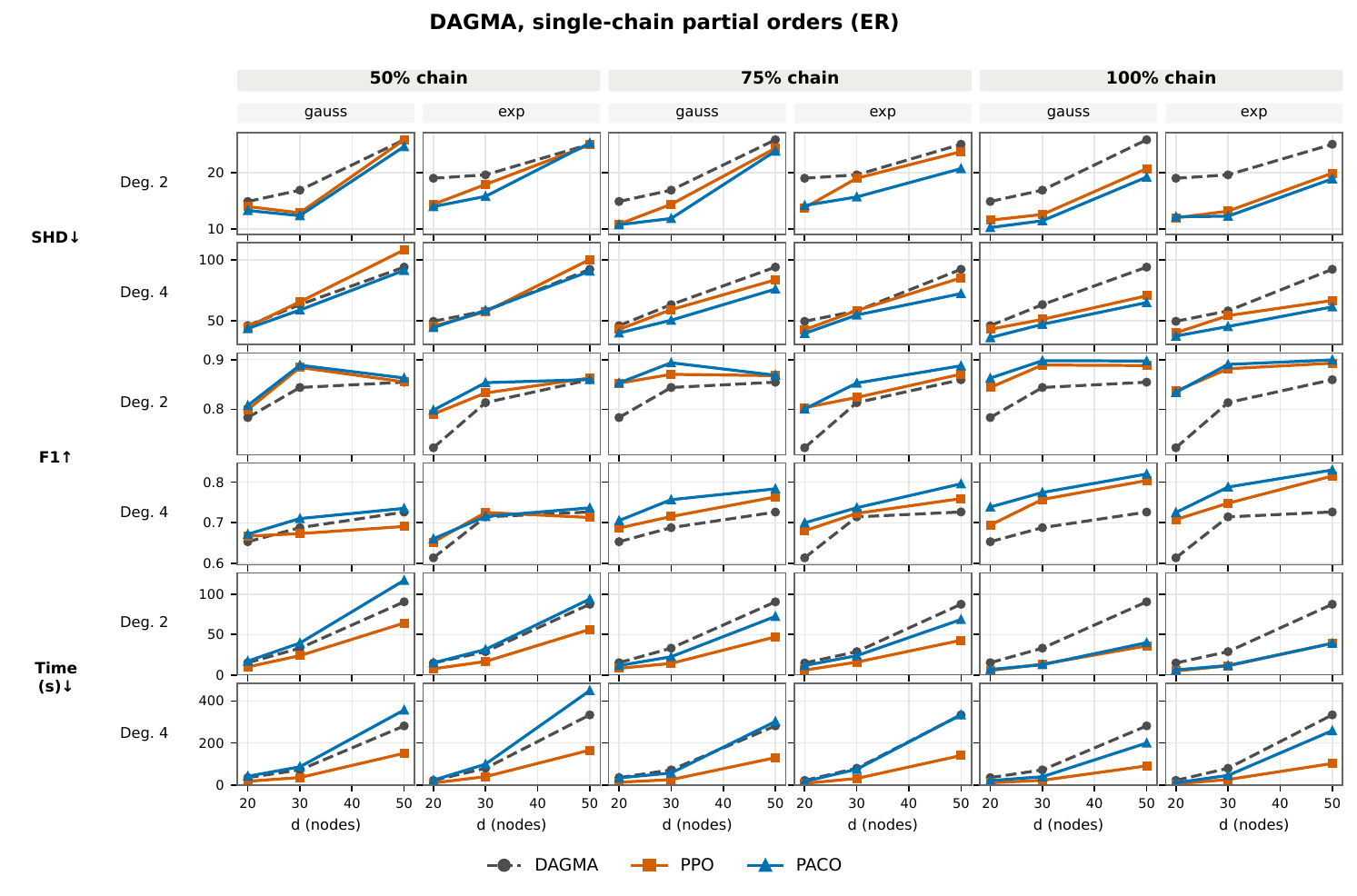}
    \caption{DAGMA on ER graphs, single-chain priors. Each panel: metric vs.\ $d\in\{20,30,50\}$ for unconstrained DAGMA (gray dashed), PPO-DAGMA (orange), PACO-DAGMA (blue); points are means over $K{=}10$ seeds. PACO-DAGMA often improves SHD over PPO-DAGMA; runtime shows the same general Frechet overhead pattern as linear NOTEARS, consistent with transfer across the log-determinant acyclicity formulation.}
    \label{fig:app-dagma-single-er}
\end{figure}

\begin{figure}[H]
    \centering
    \includegraphics[width=0.8\textwidth]{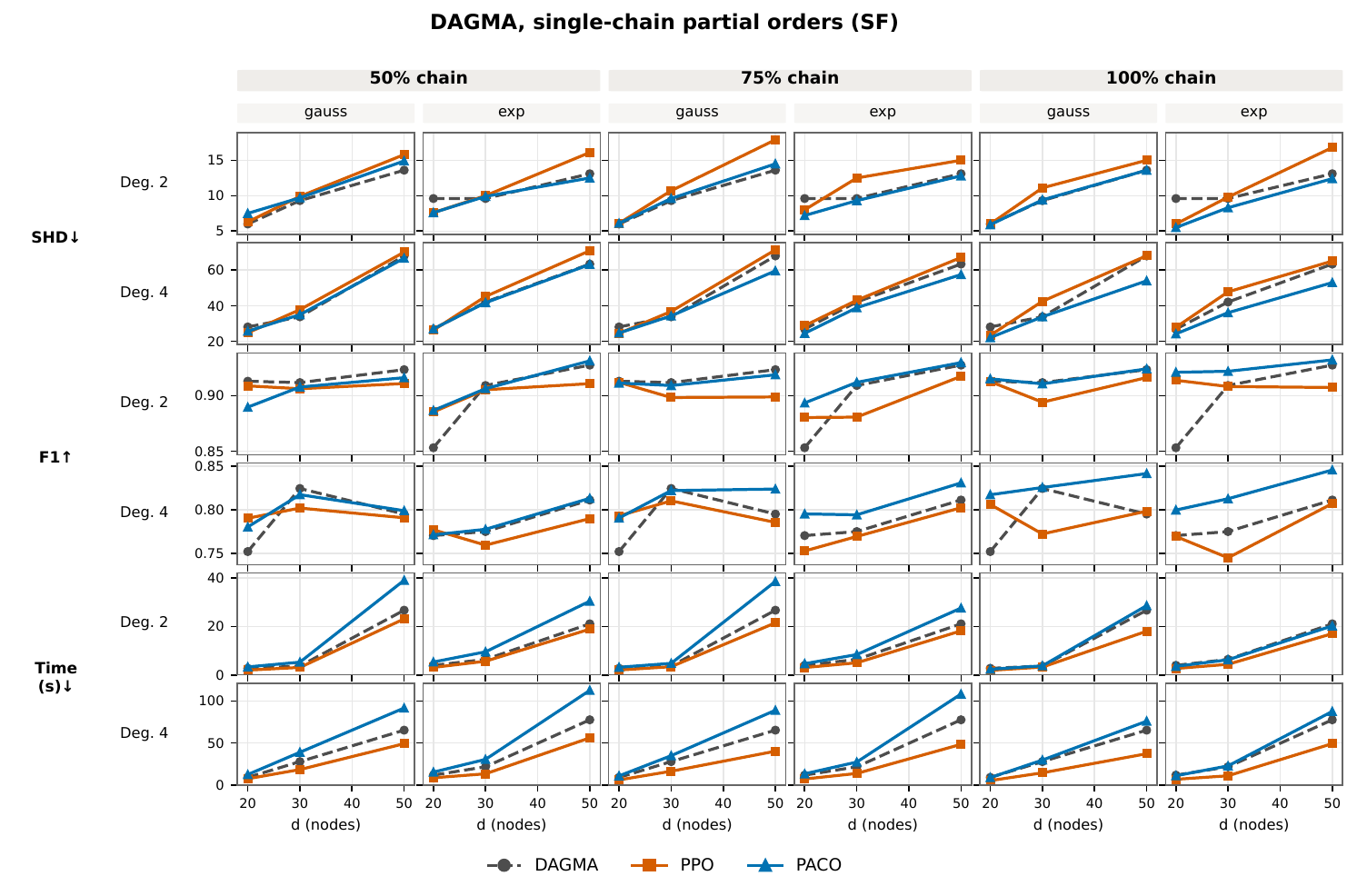}
    \caption{DAGMA on SF graphs, single-chain priors. Each panel: metric vs.\ $d\in\{20,30,50\}$ for unconstrained DAGMA (gray dashed), PPO-DAGMA (orange), PACO-DAGMA (blue); points are means over $K{=}10$ seeds. Same backbone-transfer pattern as on ER.}
    \label{fig:app-dagma-single-sf}
\end{figure}

\begin{figure}[H]
    \centering
    \includegraphics[width=\textwidth]{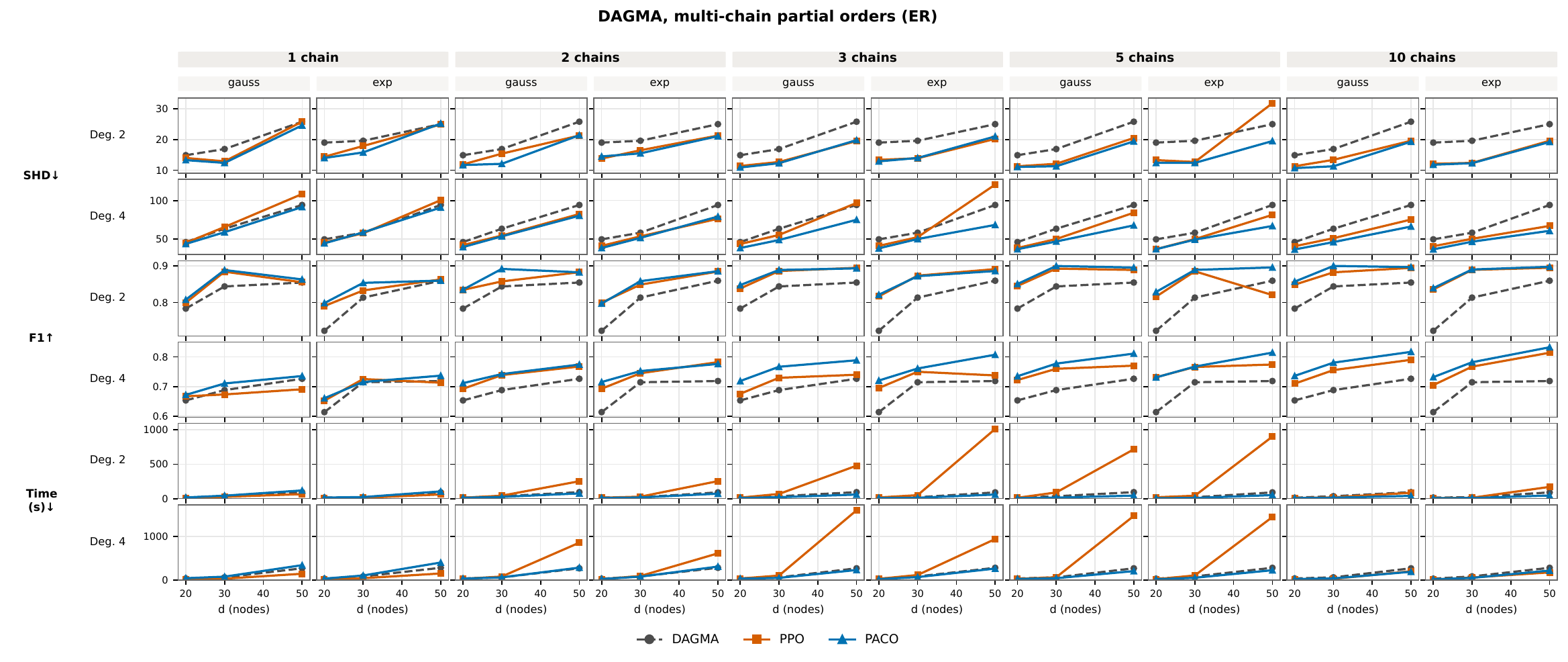}
    \caption{DAGMA on ER graphs, multi-chain priors $c\in\{1,2,3,5,10\}$ at chain length $0.5d$. Each panel: metric vs.\ $d\in\{20,30,50\}$ for unconstrained DAGMA (gray dashed), PPO-DAGMA (orange), PACO-DAGMA (blue); points are means over $K{=}10$ seeds. PACO-DAGMA often improves SHD over PPO-DAGMA and can be faster in multi-chain settings, paralleling the linear-backbone result.}
    \label{fig:app-dagma-multi-er}
\end{figure}

\begin{figure}[H]
    \centering
    \includegraphics[width=\textwidth]{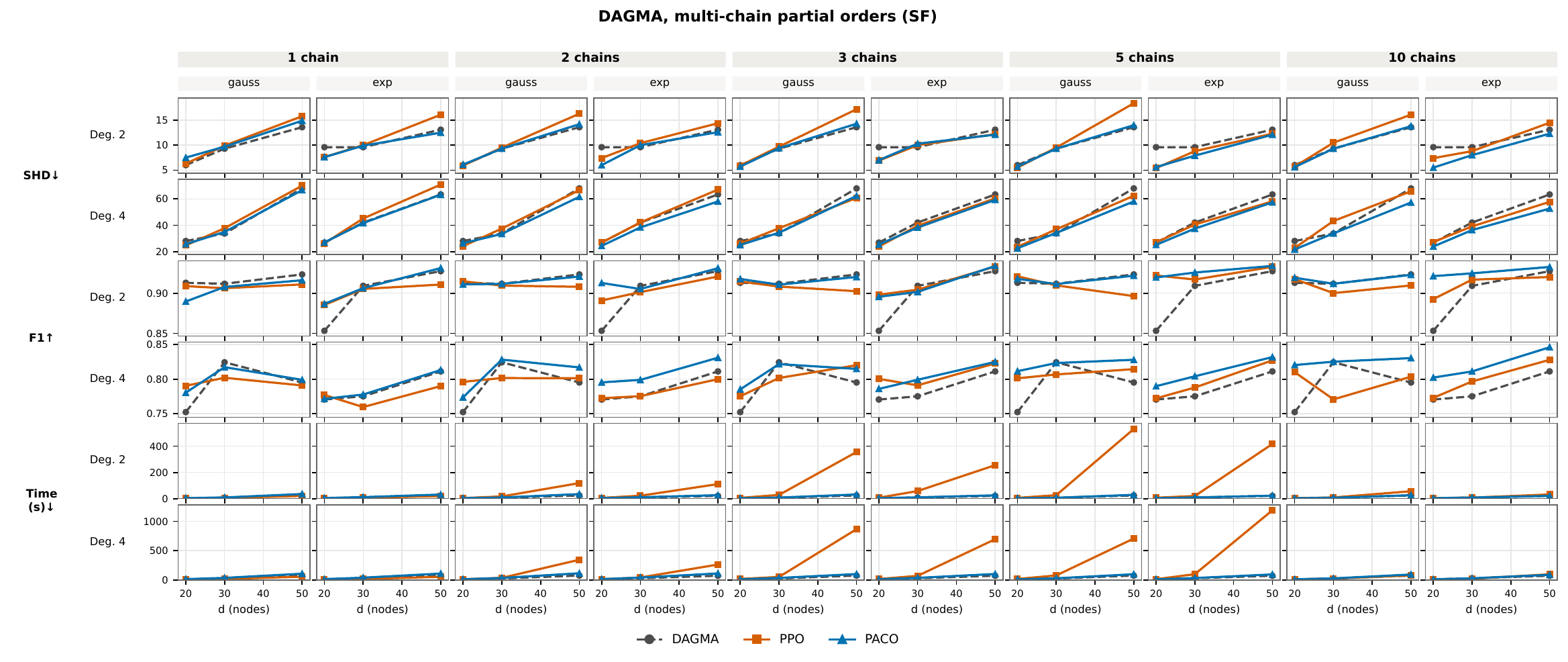}
    \caption{DAGMA on SF graphs, multi-chain priors $c\in\{1,2,3,5,10\}$ at chain length $0.5d$. Each panel: metric vs.\ $d\in\{20,30,50\}$ for unconstrained DAGMA (gray dashed), PPO-DAGMA (orange), PACO-DAGMA (blue); points are means over $K{=}10$ seeds. PACO-DAGMA's runtime advantage depends on $c$ and the induced $|\mathcal{P}(O^-)|$; its crossover relative to ER varies across settings.}
    \label{fig:app-dagma-multi-sf}
\end{figure}

\clearpage
\subsection{Nonlinear NOTEARS-MLP Results}

\begin{figure}[H]
    \centering
    \includegraphics[width=0.5\textwidth]{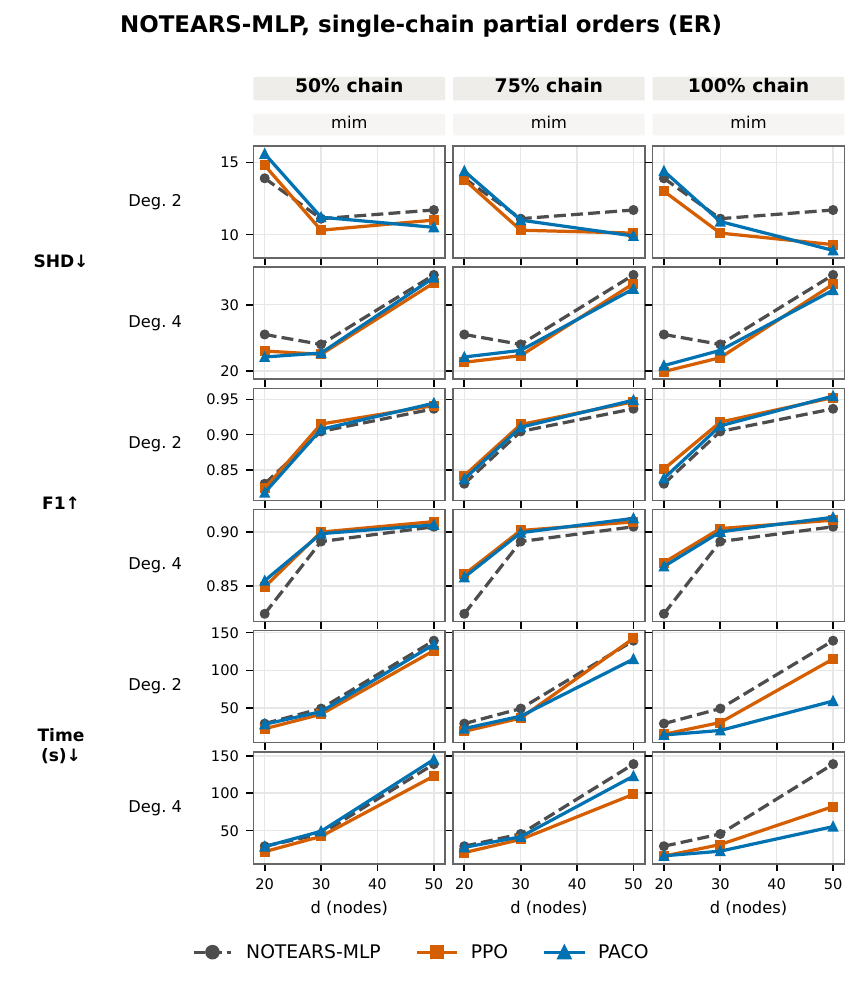}
    \caption{NOTEARS-MLP on ER graphs, single-chain priors (single \texttt{mim} noise). Each panel: metric vs.\ $d\in\{20,30,50\}$ for unconstrained NOTEARS-MLP (gray dashed), PPO-MLP (orange), PACO-MLP (blue); points are means over $K{=}10$ seeds. Frechet overhead is relatively small, and PACO-MLP is faster at the $100\%$-chain prior in five of the six plotted settings.}
    \label{fig:app-mlp-single-er}
\end{figure}

\begin{figure}[H]
    \centering
    \includegraphics[width=0.5\textwidth]{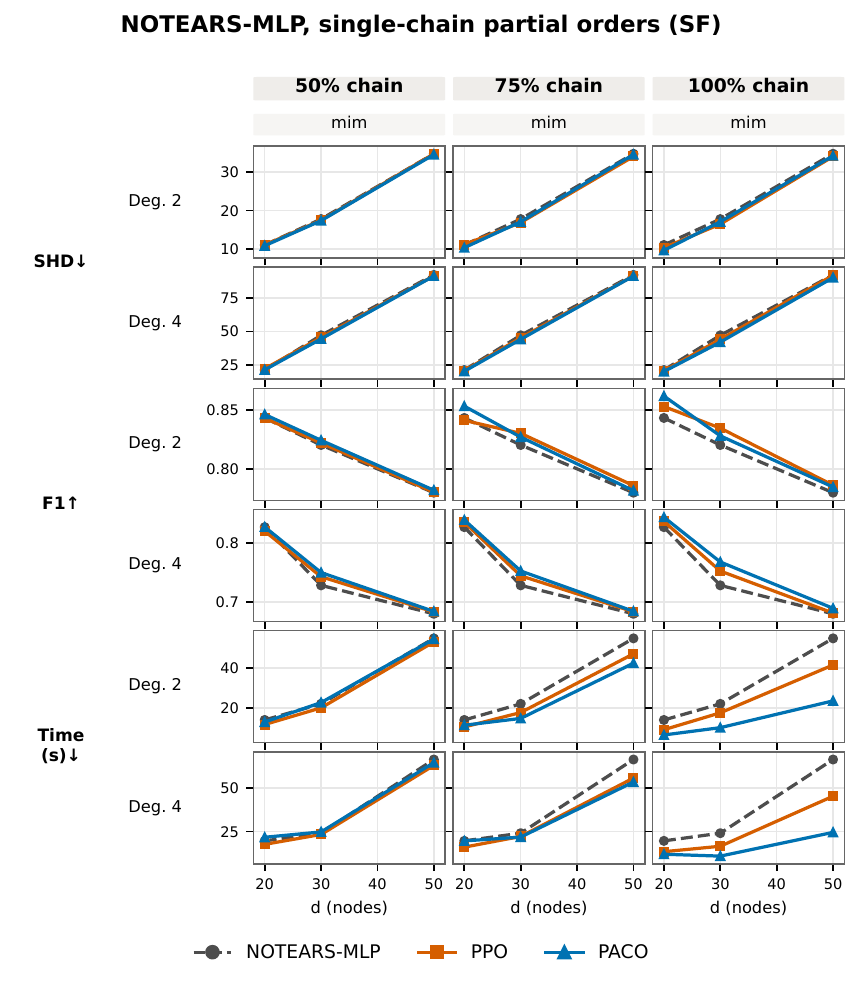}
    \caption{NOTEARS-MLP on SF graphs, single-chain priors (single \texttt{mim} noise). Each panel: metric vs.\ $d\in\{20,30,50\}$ for unconstrained NOTEARS-MLP (gray dashed), PPO-MLP (orange), PACO-MLP (blue); points are means over $K{=}10$ seeds. As on ER, PACO-MLP becomes faster than PPO-MLP at the $100\%$-chain prior.}
    \label{fig:app-mlp-single-sf}
\end{figure}

\begin{figure}[H]
    \centering
    \includegraphics[width=0.65\textwidth]{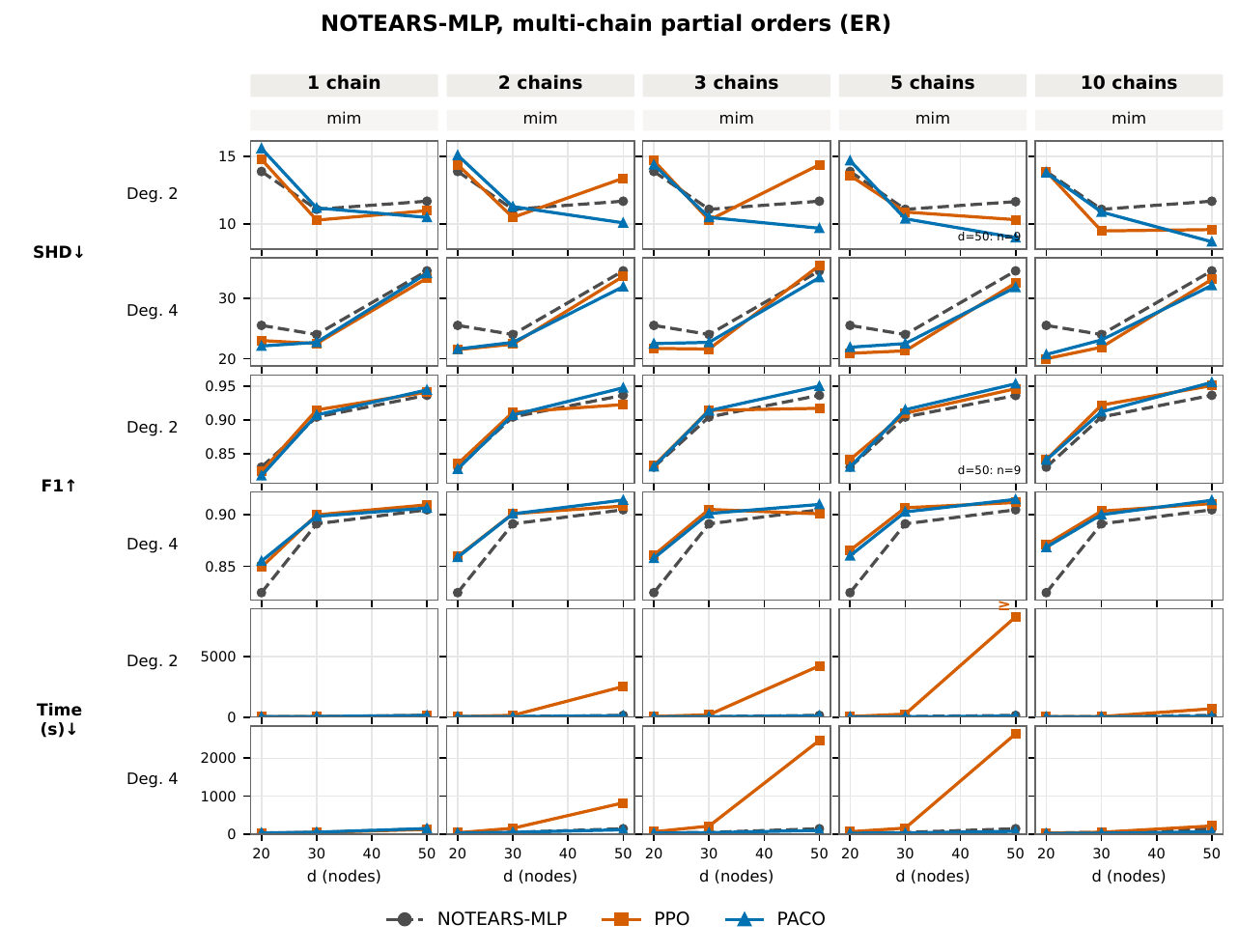}
    \caption{NOTEARS-MLP on ER graphs, multi-chain priors $c\in\{1,2,3,5,10\}$ at chain length $0.5d$ (single \texttt{mim} noise). Each panel: metric vs.\ $d\in\{20,30,50\}$ for unconstrained NOTEARS-MLP (gray dashed), PPO-MLP (orange), PACO-MLP (blue); points summarize experiments with $K{=}10$ seeds; sample counts and timeout handling are described below. PACO-MLP shows a large runtime advantage at large $c$.}
    \label{fig:app-mlp-multi-er}
\end{figure}

\begin{figure}[H]
    \centering
    \includegraphics[width=0.65\textwidth]{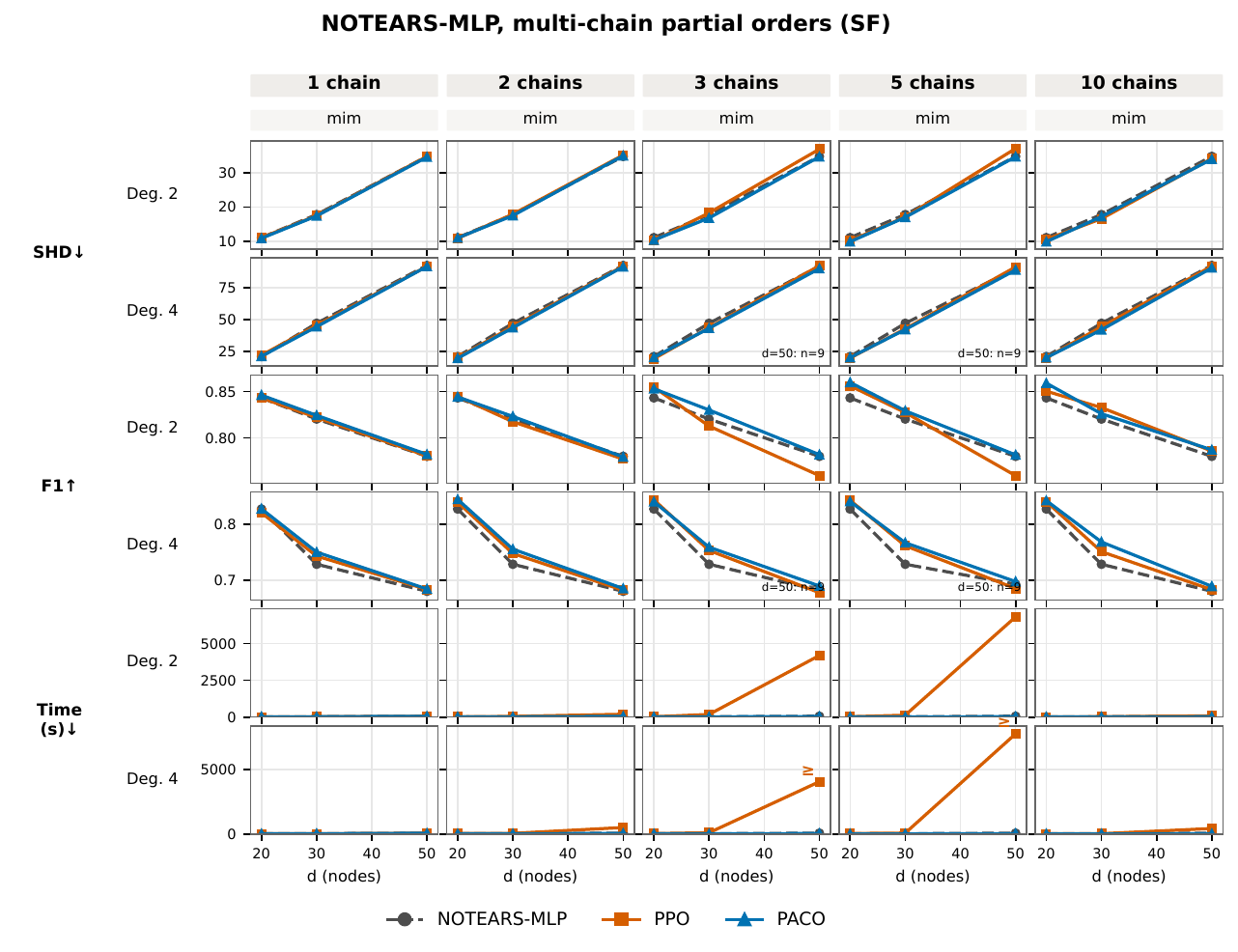}
    \caption{NOTEARS-MLP on SF graphs, multi-chain priors $c\in\{1,2,3,5,10\}$ at chain length $0.5d$ (single \texttt{mim} noise). Each panel: metric vs.\ $d\in\{20,30,50\}$ for unconstrained NOTEARS-MLP (gray dashed), PPO-MLP (orange), PACO-MLP (blue); points summarize experiments with $K{=}10$ seeds; sample counts and timeout handling are described below. PACO-MLP's reported runtime lead at large $c$ is often wider on SF than on ER.}
    \label{fig:app-mlp-multi-sf}
\end{figure}

Recovery metrics and obedience use completed matched pairs, with counts in Table~\ref{tab:appendix-full-synthetic}; the NOTEARS-MLP results for one chain of length $0.5d$ come from the experiments varying chain count. Runtime summaries retain all attempted pairs; the three PPO-MLP timeouts contribute their 5.5-hour limits to lower-bound means marked $\ge$, without imputed recovery metrics. Main-figure bootstrap intervals resample datasets within graph/noise/density settings, retaining paired methods and priors together; plotted path counts are bin medians.

\clearpage
\section{Sensitivity to Variable Scaling}
\label{app:variable-scaling}
We compare linear NOTEARS, PPO, PACO, and NOTIME \citep{berrevoets2025notime} under variable rescaling, using $K=10$ independently seeded linear SEMs at each $d\in\{20,50\}$. ER graphs have $d$ edges, coefficients in $[-2,-0.5]\cup[0.5,2]$, unit-scale exponential noise, and $n=1000$ observations, differing from the main grid.

\paragraph{Paired scale transformations.}
Each dataset has three views: original, centered and standardized to unit sample variance, and centered and rescaled to reverse the rank order of marginal standard deviations. All views share the same underlying graph and observations. PPO and PACO share one-chain or five-chain priors, each chain covering $0.5d$ variables, fixed across views. NOTEARS and NOTIME use no prior.

\paragraph{Settings.}
The least-squares methods use $\lambda_1=\omega=0.3$, with $\eta=1$ for PACO. NOTIME uses ICA initialization and dimension-specific calibration on three additional SEMs, disjoint from testing, across all three views. Selection minimizes mean SHD among candidates that converge and return DAGs in all nine calibration cases, breaking ties by FDR and edge count. Its dependence-penalty weight, regularization, and threshold $(\gamma,\lambda_1,\omega)$ are $(10,0.001,0.3)$ for $d=20$ and $(10^{13},0.01,0.3)$ for $d=50$, fixed across test views.

\begin{table}[H]
\centering
\small
\caption{SHD under variable rescaling (lower is better), mean $\pm$ standard deviation over $K=10$ paired datasets per cell.}
\label{tab:variable-scaling}
\begin{tabular}{rlccc}
\toprule
$d$ & Method & Original & Standardized & Reverse scale \\
\midrule
20 & NOTEARS & $4.5\pm1.8$ & $13.8\pm2.8$ & $23.3\pm3.3$ \\
20 & NOTIME & $5.6\pm4.9$ & $7.4\pm6.4$ & $15.3\pm4.8$ \\
20 & PPO (1 chain) & $4.0\pm1.9$ & $13.0\pm1.9$ & $22.7\pm3.7$ \\
20 & PACO (1 chain) & $4.1\pm2.2$ & $13.1\pm2.1$ & $22.5\pm2.6$ \\
20 & PPO (5 chains) & $2.8\pm1.3$ & $10.6\pm2.2$ & $23.4\pm4.7$ \\
20 & PACO (5 chains) & $2.6\pm1.4$ & $10.3\pm2.2$ & $17.2\pm1.2$ \\
\midrule
50 & NOTEARS & $6.4\pm1.5$ & $36.1\pm4.6$ & $55.1\pm4.6$ \\
50 & NOTIME & $57.8\pm16.6$ & $53.4\pm18.6$ & $59.0\pm17.6$ \\
50 & PPO (1 chain) & $5.7\pm1.3$ & $32.8\pm3.9$ & $54.8\pm6.7$ \\
50 & PACO (1 chain) & $6.1\pm1.7$ & $33.0\pm5.4$ & $53.6\pm6.3$ \\
50 & PPO (5 chains) & $5.1\pm1.5$ & $29.0\pm2.9$ & $54.2\pm8.2$ \\
50 & PACO (5 chains) & $5.0\pm1.6$ & $25.0\pm3.1$ & $40.8\pm4.0$ \\
\bottomrule
\end{tabular}
\end{table}

\paragraph{Results.}
Rescaling increases mean SHD for all least-squares methods, although five-chain PACO improves over matched PPO in all six dimension--view combinations. Its recovery still degrades: from original to reverse-scale data, mean TPR falls from $0.875$ to $0.180$ at $d=20$ and from $0.906$ to $0.224$ at $d=50$. NOTIME improves SHD over NOTEARS on transformed data at $d=20$, but has higher SHD and substantial variability at $d=50$.

Five learned graphs are cyclic: three PPO outputs at $d=20$ under reverse scaling (one with one chain and two with five chains), one one-chain PPO output at $d=50$ under reverse scaling, and one one-chain PACO output at $d=50$ under standardization. Three NOTIME fits at $d=50$, one per view, did not meet the convergence criterion. All are retained in the metrics. Informative priors help, but PACO retains its least-squares backbone's scale sensitivity and statistical limitations.

\clearpage
\begingroup
\setlength{\intextsep}{6pt}
\setlength{\parskip}{3pt}
\renewcommand{\arraystretch}{0.9}
\section{Experiments with Incorrect Partial-Order Priors}
\label{app:incorrect-priors}
We compare an original prior $O$ with $O^\top$, reversing all supplied relations while preserving acyclicity and maximal-path count. This severe stress test reverses all supplied relations; relations between truly incomparable variables remain non-conflicting after reversal. Thus, full transposition does not imply that every supplied relation contradicts a true ancestor relation.

\paragraph{Paired experiment.}
We use Gaussian-noise linear ER SEMs with $d\in\{20,30,50\}$, $s=2$, $n=4d$, and $K=10$ datasets per dimension. PPO and PACO share each dataset's compatible \texttt{chain\_5\_50} prior and its exact transpose. At $d=20,30,50$, respectively, $44.6\%$, $39.2\%$, and $26.3\%$ of transposed closure relations conflict with true ancestor relations on average; the remainder concern incomparable variables. Both methods use $\lambda_1=\omega=0.3$, with $\eta=1$ for PACO.

\begin{table}[H]
\centering
\footnotesize
\setlength{\tabcolsep}{3pt}
\caption{Original versus transposed priors: SHD is mean $\pm$ standard deviation; TPR and FDR are means over $K=10$ datasets per configuration. Obed and DAG are the fractions obeying the supplied prior and returning acyclic graphs. All 120 outputs are included.}
\label{tab:incorrect-priors}
\begin{tabular}{rllccccc}
\toprule
$d$ & Prior & Method & SHD $\downarrow$ & TPR $\uparrow$ & FDR $\downarrow$ & Obed & DAG \\
\midrule
20 & Original & PPO & $11.7\pm4.8$ & 0.782 & 0.093 & 1.00 & 1.00 \\
20 & Original & PACO & $11.2\pm3.9$ & 0.792 & 0.088 & 1.00 & 1.00 \\
20 & Transposed & PPO & $55.7\pm6.6$ & 0.150 & 0.803 & 0.00 & 0.60 \\
20 & Transposed & PACO & $50.0\pm3.1$ & 0.027 & 0.941 & 1.00 & 1.00 \\
\midrule
30 & Original & PPO & $11.2\pm3.2$ & 0.850 & 0.041 & 1.00 & 1.00 \\
30 & Original & PACO & $11.1\pm3.3$ & 0.852 & 0.041 & 1.00 & 1.00 \\
30 & Transposed & PPO & $91.2\pm9.0$ & 0.222 & 0.785 & 0.00 & 0.20 \\
30 & Transposed & PACO & $76.1\pm5.0$ & 0.017 & 0.966 & 1.00 & 1.00 \\
\midrule
50 & Original & PPO & $19.4\pm4.9$ & 0.836 & 0.036 & 1.00 & 1.00 \\
50 & Original & PACO & $19.5\pm5.0$ & 0.836 & 0.037 & 1.00 & 1.00 \\
50 & Transposed & PPO & $119.0\pm18.7$ & 0.404 & 0.606 & 0.00 & 0.50 \\
50 & Transposed & PACO & $134.3\pm6.2$ & 0.018 & 0.969 & 1.00 & 1.00 \\
\bottomrule
\end{tabular}
\end{table}

\paragraph{Results.}
Transposition substantially degrades both methods. PACO always obeys the supplied prior and returns a DAG, yet mean TPR falls below $0.03$ and FDR exceeds $0.93$. Enforcing the reversed relations suppresses true causal directions, even when the returned graph satisfies every supplied constraint. PPO obeys none of the transposed priors and sometimes returns cyclic outputs.

\paragraph{Extension across graph and noise settings.}
We extend the transposed-prior experiment to $d=50$, Gaussian/exponential noise, ER/SF graphs, and $s\in\{2,4\}$, retaining $n=4d$ and $K=10$ (Table~\ref{tab:incorrect-priors-grid}). The Gaussian ER $s=2$ transposed-prior results at $d=50$ in Table~\ref{tab:incorrect-priors} are also included here.

\begin{table}[H]
\centering
\footnotesize
\setlength{\tabcolsep}{3pt}
\caption{Transposed priors at $d=50$, $K=10$ per configuration. Metrics follow Table~\ref{tab:incorrect-priors}; non-DAG outputs are retained.}
\label{tab:incorrect-priors-grid}
\begin{tabular}{llccccc}
\toprule
Noise/graph/$s$ & Method & SHD $\downarrow$ & TPR $\uparrow$ & FDR $\downarrow$ & Obed & DAG \\
\midrule
Gauss./ER/2 & PPO & $119.0\pm18.7$ & 0.404 & 0.606 & 0.00 & 0.50 \\
Gauss./ER/2 & PACO & $134.3\pm6.2$ & 0.018 & 0.969 & 1.00 & 1.00 \\
Gauss./ER/4 & PPO & $269.4\pm37.2$ & 0.092 & 0.839 & 0.00 & 0.10 \\
Gauss./ER/4 & PACO & $242.0\pm5.8$ & 0.024 & 0.931 & 1.00 & 1.00 \\
Gauss./SF/2 & PPO & $117.7\pm27.4$ & 0.193 & 0.713 & 0.00 & 0.50 \\
Gauss./SF/2 & PACO & $105.8\pm4.2$ & 0.025 & 0.915 & 1.00 & 1.00 \\
Gauss./SF/4 & PPO & $194.6\pm5.9$ & 0.073 & 0.656 & 0.00 & 0.30 \\
Gauss./SF/4 & PACO & $198.0\pm5.3$ & 0.029 & 0.840 & 1.00 & 1.00 \\
Exp./ER/2 & PPO & $128.6\pm16.0$ & 0.327 & 0.691 & 0.00 & 0.50 \\
Exp./ER/2 & PACO & $135.0\pm7.1$ & 0.019 & 0.967 & 1.00 & 1.00 \\
Exp./ER/4 & PPO & $269.1\pm45.2$ & 0.210 & 0.770 & 0.00 & 0.30 \\
Exp./ER/4 & PACO & $236.7\pm5.6$ & 0.009 & 0.966 & 1.00 & 1.00 \\
Exp./SF/2 & PPO & $104.5\pm20.2$ & 0.228 & 0.665 & 0.00 & 0.50 \\
Exp./SF/2 & PACO & $106.8\pm4.5$ & 0.026 & 0.919 & 1.00 & 1.00 \\
Exp./SF/4 & PPO & $195.4\pm10.5$ & 0.058 & 0.669 & 0.00 & 0.30 \\
Exp./SF/4 & PACO & $197.2\pm5.1$ & 0.030 & 0.839 & 1.00 & 1.00 \\
\bottomrule
\end{tabular}
\end{table}

Across the 80 pairs, PACO always returns a DAG obeying the prior despite poor recovery; PPO obeys none and returns 30 DAGs. Prior obedience therefore does not imply accurate recovery. PACO does not detect or correct incorrect priors; these results concern fully transposed priors.
\par
\endgroup

\clearpage
\section*{NeurIPS Paper Checklist}
\begin{enumerate}

\item {\bf Claims}
    \item[] Question: Do the main claims made in the abstract and introduction accurately reflect the paper's contributions and scope?
    \item[] Answer: \answerYes{} %
    \item[] Justification: All the main claims are supported by our theoretical and experimental results.

\item {\bf Limitations}
    \item[] Question: Does the paper discuss the limitations of the work performed by the authors?
    \item[] Answer: \answerYes{} %
    \item[] Justification: We discussed the limitations of our work in Section~\ref{sec:limitations}

\item {\bf Theory assumptions and proofs}
    \item[] Question: For each theoretical result, does the paper provide the full set of assumptions and a complete (and correct) proof?
    \item[] Answer: \answerYes{} %
    \item[] Justification: Theorem~1 (Section~\ref{sec:methodology}) states its assumptions explicitly ($O^+$ is the strict transitive closure of an acyclic partial-order prior, $\eta>0$) and is followed by a complete proof in the main body. 

    \item {\bf Experimental result reproducibility}
    \item[] Question: Does the paper fully disclose all the information needed to reproduce the main experimental results of the paper to the extent that it affects the main claims and/or conclusions of the paper (regardless of whether the code and data are provided or not)?
    \item[] Answer: \answerYes{} %
    \item[] Justification: Section~\ref{sec:experiments} fully specifies the synthetic grid, sample sizes, $K{=}10$ seeded repeats, prior regimes, and Sachs setup; Appendix~\ref{app:algorithm} provides the PACO algorithm with default hyperparameters; all priors and data are seeded deterministically.

\item {\bf Open access to data and code}
    \item[] Question: Does the paper provide open access to the data and code, with sufficient instructions to faithfully reproduce the main experimental results, as described in supplemental material?
    \item[] Answer: \answerNo{} %
    \item[] Justification: All datasets are publicly available; code is withheld for policy reasons. The paper provides the full PACO algorithm (Appendix~\ref{app:algorithm}), default hyperparameters, and the seeded data/prior-generation scheme (Section~\ref{sec:experiments}) required to reproduce the main results.

\item {\bf Experimental setting/details}
    \item[] Question: Does the paper specify all the training and test details (e.g., data splits, hyperparameters, how they were chosen, type of optimizer) necessary to understand the results?
    \item[] Answer: \answerYes{} %
    \item[] Justification: Section~\ref{sec:experiments} specifies sample sizes, $K{=}10$ seeded repeats, and prior regimes (no train/test split is used). Appendix~\ref{app:algorithm} lists hyperparameter defaults and the L-BFGS-B inner-solver setup; defaults follow NOTEARS-family conventions, and the choice of $\eta=1$ is supported by the sweep in Appendix~\ref{app:eta-ablation}.

\item {\bf Experiment statistical significance}
    \item[] Question: Does the paper report error bars suitably and correctly defined or other appropriate information about the statistical significance of the experiments?
    \item[] Answer: \answerYes{} %
    \item[] Justification: Sachs results and appendix result tables report mean$\pm$std; the main synthetic table reports means only for compactness, and Figure~\ref{fig:main-runtime} reports descriptive $95\%$ bootstrap confidence intervals.

\item {\bf Experiments compute resources}
    \item[] Question: For each experiment, does the paper provide sufficient information on the computer resources (type of compute workers, memory, time of execution) needed to reproduce the experiments?
    \item[] Answer: \answerYes{} %
    \item[] Justification: Hardware (CPU and GPU) and per-experiment wall-clock runtime are reported in the appendix. 
    
\item {\bf Code of ethics}
    \item[] Question: Does the research conducted in the paper conform, in every respect, with the NeurIPS Code of Ethics \url{https://neurips.cc/public/EthicsGuidelines}?
    \item[] Answer: \answerYes{} %
    \item[] Justification: We are guided by the NeurIPS Code of Ethics when conducting this research.

\item {\bf Broader impacts}
    \item[] Question: Does the paper discuss both potential positive societal impacts and negative societal impacts of the work performed?
    \item[] Answer: \answerNA{} %
    \item[] Justification: We didn't include a dedicated discussion of societal impact, the question is not applicable to this work.
    
\item {\bf Safeguards}
    \item[] Question: Does the paper describe safeguards that have been put in place for responsible release of data or models that have a high risk for misuse (e.g., pre-trained language models, image generators, or scraped datasets)?
    \item[] Answer: \answerNA{} %
    \item[] Justification: The paper doesn't introduce any dataset or model, the question is not applicable to this work.

\item {\bf Licenses for existing assets}
    \item[] Question: Are the creators or original owners of assets (e.g., code, data, models), used in the paper, properly credited and are the license and terms of use explicitly mentioned and properly respected?
    \item[] Answer: \answerYes{} %
    \item[] Justification: We appropriately credit all used assets, specify their licenses, and adhere to their terms of use.

\item {\bf New assets}
    \item[] Question: Are new assets introduced in the paper well documented and is the documentation provided alongside the assets?
    \item[] Answer: \answerNA{} %
    \item[] Justification: This paper does not release any new assets.

\item {\bf Crowdsourcing and research with human subjects}
    \item[] Question: For crowdsourcing experiments and research with human subjects, does the paper include the full text of instructions given to participants and screenshots, if applicable, as well as details about compensation (if any)? 
    \item[] Answer: \answerNA{} %
    \item[] Justification: The work doesn't involve any crowdsourcing nor research with human subjects.

\item {\bf Institutional review board (IRB) approvals or equivalent for research with human subjects}
    \item[] Question: Does the paper describe potential risks incurred by study participants, whether such risks were disclosed to the subjects, and whether Institutional Review Board (IRB) approvals (or an equivalent approval/review based on the requirements of your country or institution) were obtained?
    \item[] Answer: \answerNA{} %
    \item[] Justification: The paper does not involve crowdsourcing nor research with human subjects.

\item {\bf Declaration of LLM usage}
    \item[] Question: Does the paper describe the usage of LLMs if it is an important, original, or non-standard component of the core methods in this research? Note that if the LLM is used only for writing, editing, or formatting purposes and does \emph{not} impact the core methodology, scientific rigor, or originality of the research, declaration is not required.
    \item[] Answer: \answerNA{} %
    \item[] Justification: LLMs are not used as a component of the core methodology, experiments, or evaluation in this research. 

\end{enumerate}

\end{document}